\documentclass{article}

\usepackage{arxiv}

\usepackage[T1]{fontenc}
\usepackage{tgtermes,tgheros,tgcursor}
\usepackage{amsmath}        
\usepackage{amssymb}        
\usepackage{amsfonts}       
\usepackage{hyperref}       
\usepackage{url}            
\usepackage{booktabs}       
\usepackage{nicefrac}       
\usepackage{microtype}      
\usepackage{cleveref}       
\usepackage{graphicx}
\usepackage{xcolor}
\usepackage{natbib}
\usepackage{doi}

\title{CodeDrive: An Agentic Code World Model for Autonomous Driving}

\date{}

\author{
    \textbf{Zengmao Wang}$^{1,2,3}$ \quad
    \textbf{Wei Gao}$^{1,3,*}$ \quad
    \textbf{Shuhan Shen}$^{1,3}$ \quad
    \textbf{Kaicheng Zhang}$^{4}$ \\[2pt]
    \textbf{Run Wang}$^{2}$ \quad
    \textbf{Qian Zhang}$^{2}$ \quad
    \textbf{Guoli Wang}$^{2,\dagger}$ \\[5pt]
    \small $^{1}$University of Chinese Academy of Sciences \quad $^{2}$Horizon Robotics \\
    \small $^{3}$Institute of Automation \quad $^{4}$Anyverse \\[3pt]
    \small $^{*}$Corresponding author \qquad $^{\dagger}$Project Leader
}

\renewcommand{\shorttitle}{CodeDrive: An Agentic Code World Model for Autonomous Driving}

\hypersetup{
    hidelinks,
    pdftitle={CodeDrive: An Agentic Code World Model for Autonomous Driving},
	pdfsubject={Autonomous Driving, World Model},
	pdfauthor={Zengmao Wang, Wei Gao, Shuhan Shen, Kaicheng Zhang, Run Wang, Qian Zhang, Guoli Wang},
	pdfkeywords={Autonomous Driving, World Model, 3D Scene Reconstruction, Video Generation},
}

\begin{document}
\maketitle

\begin{abstract}
Autonomous driving simulation requires changing the camera viewpoint or scene layout within a recorded driving scenario and generating realistic videos consistent with those interventions. Existing generative world models often lack a directly editable 3D world state, making it difficult to preserve spatial relationships as the viewpoint changes. Conventional 3D simulators support precise editing, but building realistic road scenes is costly.
We introduce CodeDrive, an editable driving world model that decouples 3D world representation from pixel rendering. Executable scene code describes the positions, shapes, and motion of objects, while a generative model synthesizes their appearance. This division removes the need to recover photorealistic detail during reconstruction. A multimodal large language model extracts semantic observations from real driving logs. We use projection errors across views to select views for further inspection, collect additional observations, and refine the 3D layout. By explicitly editing the scene code, we construct counterfactual world states with different object layouts, motion trajectories, and viewpoints. These states provide structural conditions that guide a generative world renderer in synthesizing realistic driving videos consistent with the interventions.
Across two driving datasets, CodeDrive reconstructs scenes more accurately and uses fewer tokens than direct layout editing by the same multimodal model. Fine-tuned solely on public data, CodeDrive achieves the lowest FVD-16 among the methods evaluated across both 6-second and 10-second evaluations on nuScenes. We will release our code, model weights, and data. Our project page is available at \url{https://wzm206.github.io/CodeDrive}.
\end{abstract}


\section{Introduction}
\label{sec:intro}

Multimodal large language models (MLLMs) can now generate code for realistic 3D assets and scenes that can be rendered directly, as illustrated by Frontier3DBench~\citep{lin2026frontier3dbench} and SceneSmith~\citep{pfaff2026scenesmith}. This capability simplifies counterfactual changes and interactive scene editing for game development, digital content creation, and indoor simulation. Applying this approach to driving world models for closed-loop simulation, data augmentation, and safety evaluation presents two major challenges. First, directly rendered images retain a synthetic, computer-generated appearance. The visual gap between these images and real road footage limits their usefulness as substitutes for real data in downstream perception and planning. Second, refining a single detailed scene often requires many rounds of visual inspection and correction. Recovering accurate geometry is particularly difficult in complex, rare outdoor driving scenarios, making this process prohibitively expensive at the scale of large driving datasets.

Existing approaches to driving world modeling also struggle to combine visual realism with precise, 3D-consistent editing. Generative video world models have made substantial progress in visual quality, generation speed, and control through high-definition (HD) maps, 3D boxes, and text. However, these conditions typically provide sparse cues projected into individual frames. The models lack a persistent, explicit 3D state that encodes entity identities and occlusion relationships. To change a car's color, remove a tree, or capture a scene from a novel viewpoint, they often have to re-synthesize the scene from scratch under modified conditions. This makes long-term geometric consistency and precise, reproducible counterfactual control difficult to guarantee. Explicit 3D reconstruction methods based on neural radiance fields (NeRF) or 3D Gaussian splatting (3DGS) can render a scene consistently from multiple viewpoints. However, they couple geometry and appearance in continuous implicit fields or dense point clouds, making it difficult to isolate semantic objects for insertion, removal, or replacement and to generalize to unseen regions exposed by large counterfactual edits. Recent world models conditioned on proxy geometry, such as WorldRender~\citep{luo2026worldrender}, also address scene reconstruction and conditional video generation. Their primary focus is simulation, with limited treatment of reconstructing scenes from real-world driving footage.

Our key observation is that an editable driving world model need not begin with a photorealistic 3D reconstruction. Compact 3D scene code can explicitly describe which objects are present, where they are, and how they move. A generative model can learn view-dependent appearance details such as texture and lighting from real videos. We build on this observation to develop CodeDrive. Its Real-to-Code-to-Real pipeline converts real driving logs into executable 3D scene code and then uses a generative world renderer to synthesize realistic driving videos.

One challenge in reconstructing 3D scenes from driving logs is that maps and road user trajectories generally omit roadside buildings and vegetation. Changes in viewpoint and apparent scale, partial occlusions, and visual similarities within a class make it difficult to distinguish and match instances across frames. We therefore ask an MLLM to identify the regions collectively covered by objects of each class in each frame. Observations from multiple views constrain a shared set of 3D parameters. A geometric solver selects views for further inspection based on discrepancies between the projected layout and observations from real images. It then uses the additional observations to refine the layout or add missing objects.

Scene code also provides a direct means of intervention for counterfactual generation. During training, we render the 3D proxy along the recorded camera trajectory and pair the proxy video with real footage frame by frame. The world renderer learns to map scene structure to realistic appearance. At inference time, we construct counterfactual world states by changing only the specified object attributes, motion trajectories, or camera poses while keeping all other parameters fixed. Rendering the modified state produces a new proxy video that guides the model in generating footage consistent with the intervention.

On nuScenes, reconstructions obtained with three different MLLMs all improve in projection consistency over their respective initial layouts. On both nuScenes and Waymo, our method improves reconstruction accuracy and reduces average token usage by more than 45\% compared with two rounds of direct layout editing by DeepSeek. In video generation experiments on nuScenes, replacing HD maps with 3D proxies as structural conditions reduces FVD-16 by 13.2\% and also reduces camera trajectory error. With the world renderer fixed, optimizing the 3D layout improves mean box IoU for buildings and trees in generated videos by 0.88 percentage points. CodeDrive achieves the lowest trajectory errors in both counterfactual viewpoint control and ego trajectory control. For ego lane changes, it reduces absolute trajectory error (ATE) by 47.7\% relative to HorizonDrive.

We make three main contributions.
\begin{itemize}
    \item CodeDrive, an editable driving world model. We decouple world representation from rendering. Executable scene code describes object geometry and motion, and a generative world renderer synthesizes realistic appearance. This simplifies 3D reconstruction while providing stronger constraints on spatial layout and relative motion through frame-by-frame proxy rendering.
    \item Scene code optimization with geometric feedback. Multi-view projection residuals guide an MLLM in gathering additional 2D observations. A solver then refines the 3D layout under physical constraints through discrete search and continuous optimization. Compared with direct layout editing by the MLLM, this division of labor reduces token usage and improves reconstruction accuracy. The optimized layouts also bring object positions in generated videos closer to those observed in real footage.
    \item Counterfactual video generation through explicit interventions on world states. We translate edits to object attributes, motion trajectories, and camera parameters into per-frame geometric constraints. Once we reconstruct a scene, we can edit ego behavior, the motion of other road users, and the viewpoint individually or in combination to generate multiple counterfactual videos from a single driving record without retraining.
\end{itemize}

\section{Related Work}
\label{sec:related}

Driving video models such as GAIA-1~\citep{hu2023gaia}, DriveDreamer~\citep{wang2024drivedreamer}, and Vista~\citep{gao2024vista} condition generation on actions, text, or road structure. Street Gaussians~\citep{yan2024streetgaussians} reconstructs dynamic street scenes from multiple views for novel-view synthesis. WorldRender~\citep{luo2026worldrender} provides proxy renderings across modalities and levels of fidelity to learn the mapping from scene structure to appearance. Editing a camera, a vehicle, or a roadside object independently in the same driving log also requires specifying which parts of the scene should change and which should remain fixed.

Recent code world models maintain world state in executable programs. Code World Model~\citep{chen2026codeworld} uses a coding agent to update state and compiles spatiotemporal constraints into a proxy video that guides visual synthesis. CoDeR~\citep{fang2026coder} translates high-level descriptions into world rules and dynamics. FastCWM~\citep{wu2026fastcwm} synchronizes code updates with video chunks to support edits during generation. Like CodeDrive, World2Code~\citep{wang2026world2code} recovers an editable 3D world from video observations and combines executable code with a video generation model to support counterfactual interventions. World2Code then uses generated videos as new observations to recursively expand the world state and its interaction rules. In autonomous driving, CodeWAM~\citep{chen2026codewam} combines an executable model of ego vehicle dynamics with visual predictions to guide driving decisions. CodeDrive builds a lightweight feedback loop from geometric residuals between real driving observations and projections of the 3D scene. A multimodal agent gathers additional semantic observations, and a geometric solver directly optimizes the scene code. This division of labor improves reconstruction accuracy and reduces the cost of each iteration by avoiding repeated calls to the video generation model during reconstruction.

Recovering scene code requires both semantics and geometry. SceneScript~\citep{avetisyan2024scenescript} represents indoor scenes with structured commands. LayoutVLM~\citep{sun2025layoutvlm} combines spatial relations inferred by a vision-language model (VLM) with differentiable pose optimization. SceneSmith~\citep{pfaff2026scenesmith} and Frontier3DBench~\citep{lin2026frontier3dbench} explore coding agents for building simulation-ready scenes and 3D assets. For recorded street scenes, a single layout must also explain observations from multiple points along the route.

Deep3DBox~\citep{mousavian2017deep3dbox} constrains projected 3D boxes using 2D detections. CubeSLAM~\citep{yang2019cubeslam}, QuadricSLAM~\citep{nicholson2018quadricslam}, and OA-SLAM~\citep{zins2022oaslam} incorporate object geometry into multi-frame optimization. These methods typically require associating observations of the same instance across frames. Adjacent roadside objects can be hard to distinguish at a distance, and occlusion changes their visible extent. We compare the union of projected boxes within each class against the observed region in each view, avoiding explicit instance matching across frames. We draw on the soft coverage formulation of Soft Rasterizer~\citep{liu2019softras} to refine object parameters continuously.

\section{Method}
\label{sec:method}

\subsection{Framework Overview}
\label{sec:problem}

\begin{figure}[t]
\centering
\includegraphics[width=\linewidth]{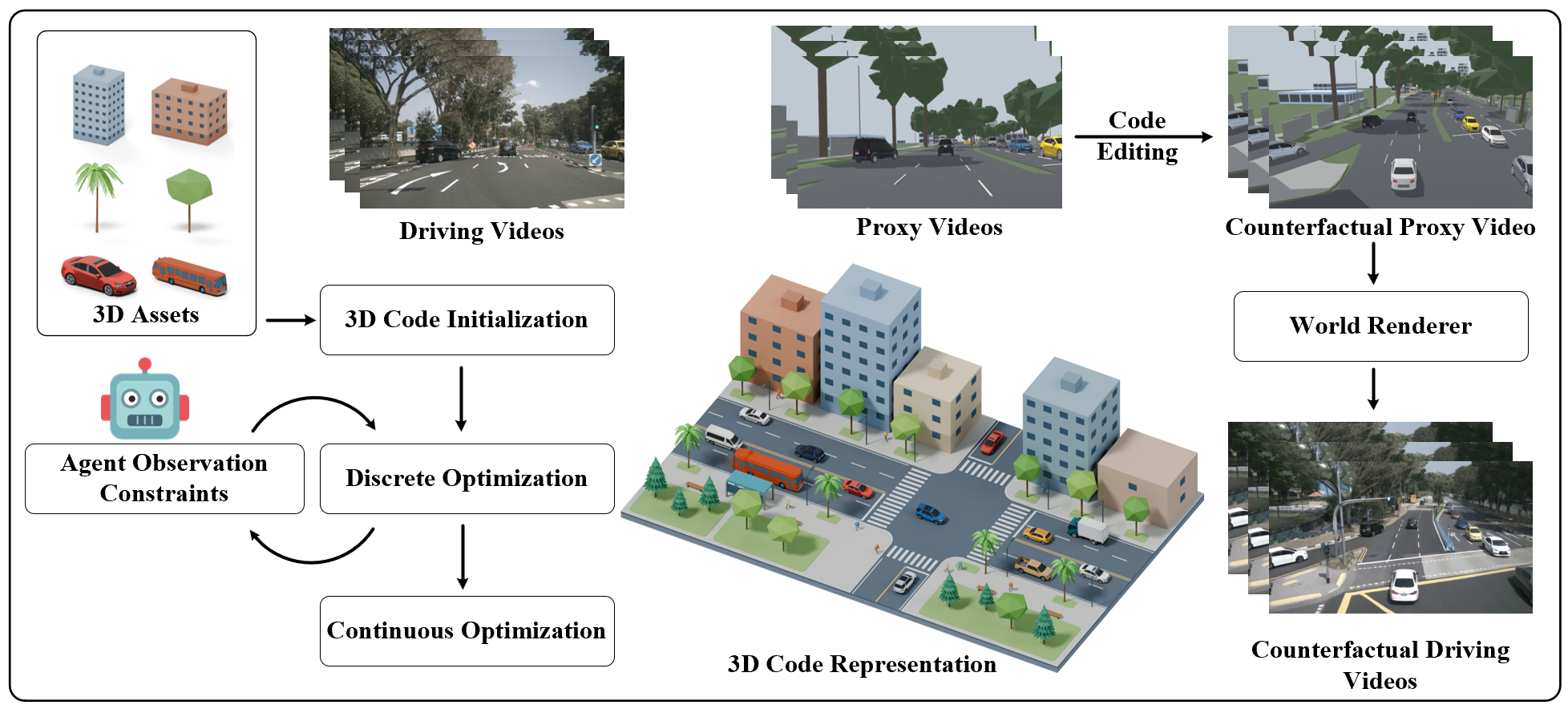}
\caption{CodeDrive generates editable videos from driving logs. The 3D proxy encodes object geometry, appearance attributes, and motion trajectories. Rendering the original or edited proxy provides the structural condition, which the world renderer combines with the first recorded frame and text to synthesize video.}
\label{fig:method_flow}
\end{figure}

Given a real driving record, we aim to recover a 3D world that can be edited repeatedly and generate a driving video corresponding to each edit. Figure~\ref{fig:method_flow} illustrates the two stages of CodeDrive. In the first stage, a Geometry-Guided Scene Coding Agent recovers scene code from recorded video and accompanying annotations to specify which objects appear and how they move. The second stage executes the code to produce a proxy video with explicit geometry and simplified appearance. A generative world renderer then adds textures, lighting, and other appearance details.

We denote the recorded video by $V_{\mathrm{real}}$ and collectively refer to the camera calibration and poses, HD map, and road user trajectories in the driving log as $\mathrm{Log}$. The optimized scene code $\mathcal S_{\mathrm{final}}$ and camera parameters $\mathrm{Camera}$ together define the world state $\mathcal W$. Rendering this state produces a proxy video $V_{\mathrm{proxy}}$ that guides video generation.
\begin{equation}
\begin{aligned}
 \mathcal S_{\mathrm{final}} &= \operatorname{Reconstruct}(V_{\mathrm{real}},\mathrm{Log}),\\
 \mathcal W &= (\mathcal S_{\mathrm{final}},\mathrm{Camera}),\\
 V_{\mathrm{proxy}} &= \operatorname{Render}(\mathcal W),\\
 V_{\mathrm{generated}} &= \operatorname{WorldRenderer}(V_{\mathrm{proxy}},I_{\mathrm{first}},c_{\mathrm{text}}).
\end{aligned}
\label{eq:framework}
\end{equation}
Here, $\mathrm{Camera}$ contains the camera intrinsics and per-frame poses, while $I_{\mathrm{first}}$ and $c_{\mathrm{text}}$ denote the first recorded frame and a text description, respectively. The graphics renderer $\operatorname{Render}$ (implemented in Blender) determines the visible structure in each frame from known geometry and camera parameters. The generative $\operatorname{WorldRenderer}$ learns from paired videos to translate this structure into realistic appearance. The intermediate proxy video allows the same scene code to support both replay along the original trajectory and counterfactual generation.

\subsection{Lightweight Asset Library and Scene Code Initialization}
\label{sec:representation}
\label{sec:layout}

\begin{figure}[t]
\centering
\includegraphics[width=0.864\linewidth]{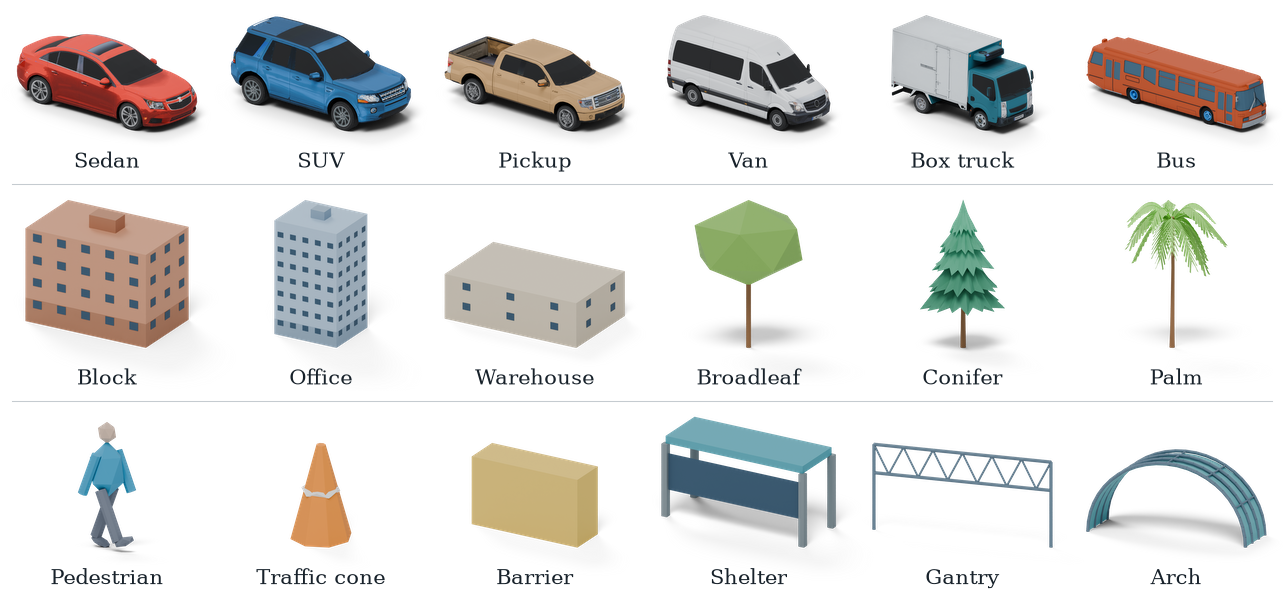}
\caption{Examples from the compact library of low-polygon parametric 3D assets. The top row shows common vehicle templates, the middle row shows building facades and tree species, and the bottom row shows pedestrians and typical roadside infrastructure. All instances support parametric scaling and appearance editing.}
\label{fig:asset_library}
\end{figure}

We formulate 3D scene construction as asset selection and instance parameter estimation using a lightweight library of parametric assets for autonomous driving (Figure~\ref{fig:asset_library}). The library covers vehicles, pedestrians, buildings, vegetation, roads, and roadside infrastructure. Each asset class uses reusable low-polygon templates or parametric geometry programs. For example, varying the footprint, height, and window spacing of a single office building template produces different building instances. Multiple scenes share templates, so the scene code stores only asset identifiers and instance parameters, eliminating the need to store a separate mesh for each instance.

Scene initialization comprises semantic planning and geometric estimation. An MLLM-based scene construction agent inspects real images to identify the objects present, their appearance, and their approximate spatial distribution. A geometric solver uses numerical algorithms based on camera projection and spatial constraints to convert the agent's coarse plan and image observations into instance positions and dimensions in world coordinates.

For scene elements with geometric annotations, we obtain their spatial states directly from the driving log. We generate road surfaces, lane markings, and boundaries from the HD map and approximate the local ground as $z=0$ in a gravity-aligned coordinate system. Before initializing vehicles, the scene construction agent selects multiple recorded views of each vehicle along its annotated trajectory. A VLM subagent identifies the vehicle type and color. For trucks, it can identify the colors of the cab and cargo compartment separately. The system then matches an asset template to the vehicle type and annotated dimensions, assigns colors to individual parts, and binds the vehicle instance to its annotated trajectory.

For static objects without 3D annotations, the scene construction agent jointly examines keyframes selected by distance traveled, heading change, and elapsed time. It estimates object classes, approximate positions, dimensions, and appearance, and marks visible regions in each view. To reduce positional ambiguity along viewing rays, we use known camera displacements to convert relative depth estimates from VGGT-Omega~\citep{wang2026vggtomega} to metric depth. When the motion baseline is insufficient, camera height and the local ground plane provide additional scale cues. Using camera calibration and depth priors, the geometric solver back-projects 2D observations into 3D, generates candidate instances near the initial plan, and selects spatially feasible static instances based on consistency with multi-view projections and depth.

We encode the road structure, dynamic instances bound to trajectories, and initially fitted static instances in executable scene code $\mathcal S_{\mathrm{init}}$. Although the MLLM can identify object classes and their visible extent, occlusion and scale ambiguity often make a single observation consistent with multiple 3D layouts. To exploit complementary information across views, we project the initial 3D instances back into each frame and use discrepancies between the projections and 2D semantic observations to guide code updates.

\subsection{Scene Code Optimization with Geometric Feedback}
\label{sec:geometry}
\label{sec:feedback}

Starting from $\mathcal S^{(0)}=\mathcal S_{\mathrm{init}}$, the geometric solver holds camera parameters, road structure, and annotated dynamic trajectories fixed in each round while adjusting the positions, dimensions, or composition of static instances. Let $\mathcal S^{(k)}$ denote the current code state and $\mathcal O^{(k)}$ the available multi-view 2D semantic observations. The solver searches a neighborhood of the current state for physically feasible candidates that better explain these observations.
\begin{equation}
 \mathcal S^{(k+1)} \approx
 \underset{\mathcal S\in\mathcal F_{\mathrm{physical}}(\mathcal S^{(k)})}{\arg\max}\;
 \mathrm{IoU}_{\mathrm{multi}}(\mathcal S,\mathcal O^{(k)}).
 \label{eq:state_update}
\end{equation}
Here, $\mathcal F_{\mathrm{physical}}(\mathcal S^{(k)})$ denotes the local feasible set for the current round. We use asset footprints to check whether candidates encroach on lanes or conflict with other static instances, supporting structures, or road users at any point in the sequence. Appendix~\ref{app:solver_details} details the class-specific settings.

Viewpoint changes and partial occlusions alter the visible extent of objects, while similarities in appearance make instances of the same class difficult to distinguish across frames. To prevent incorrect instance matches from affecting optimization, we compare 2D semantic coverage by class. For the class under consideration, let $M_{\mathrm{observed}}^t$ denote the union of observed boxes in frame $t$ of $\mathcal O^{(k)}$. We project the 3D bounding volumes of all instances of that class in candidate scene code $\mathcal S$ into the frame and take the union of their projected boxes within the image, denoted by $M_{\mathrm{projected}}^t(\mathcal S)$. We define cross-view consistency as
\begin{equation}
 \mathrm{IoU}_{\mathrm{multi}}(\mathcal S,\mathcal O^{(k)})=
 \frac{\sum_t |M_{\mathrm{observed}}^t\cap M_{\mathrm{projected}}^t(\mathcal S)|}
      {\sum_t |M_{\mathrm{observed}}^t\cup M_{\mathrm{projected}}^t(\mathcal S)|},
 \label{eq:view_consistency}
\end{equation}
where vertical bars denote pixel area. Summing areas across frames before taking the ratio gives greater weight to views with larger visible areas. We assign a score of zero when the denominator vanishes. Each pixel counts only once, so covering an already covered region again yields no gain.

During discrete updates, the solver processes instances in descending order of projected area. It temporarily removes one instance at a time, fixes all others, and samples translations, scalings, and combinations of the two. Each candidate must satisfy physical constraints and provide effective coverage in at least two views. To avoid recomputing the full image union for every candidate, we first compute the intersection area $A_{\mathrm{intersection}}$ and union area $A_{\mathrm{union}}$ in Eq.~\eqref{eq:view_consistency} for the remaining layout. Adding a candidate changes the score through only two sets of pixels,
\begin{equation}
 \mathrm{IoU}_{\mathrm{candidate}}=
 \frac{A_{\mathrm{intersection}}+A_{\mathrm{hit}}}
      {A_{\mathrm{union}}+A_{\mathrm{excess}}},
 \label{eq:exact_iou_update}
\end{equation}
where $A_{\mathrm{hit}}$ is the newly covered area within the observations and $A_{\mathrm{excess}}$ is the additional area outside the previous union. Both accumulate over all observed frames. Equation~\eqref{eq:exact_iou_update} gives exactly the same score as recomputing the entire layout. The solver writes the best candidate's position and dimensions back to the code only if its gain over the original layout exceeds a threshold. For classes that allow deletion, the solver removes an instance if it lacks support across frames and its removal substantially improves the score. Together, the accepted changes form $\mathcal S^{(k+1)}$ at the end of a search round.

The solver first updates the initial code once using sparse observations from the planning stage. The scene construction agent then independently extracts 2D observations from recorded frames spanning the sequence. The solver iterates on these observations until the code stops changing or the iteration limit is reached. To select views for the next observation round, we compute the mean projection residual of the current state $\mathcal S^{(k)}$ in each frame,
\begin{equation}
 E_{\mathrm{residual}}^t(\mathcal S^{(k)})=
 \frac{1}{|\mathcal K|}\sum_{c\in\mathcal K}\bigl(1-\mathrm{IoU}_{t,c}(\mathcal S^{(k)})\bigr),
 \label{eq:proj_residual}
\end{equation}
where $\mathcal K$ is the set of classes under consideration and $\mathrm{IoU}_{t,c}$ measures the overlap between projected and observed coverage for class $c$ in frame $t$. When both are empty, we set the class residual to zero. We pair observed frames in temporal order, retain the frame with the larger residual in each pair, and select the midpoint of a neighboring unsampled interval as a new view. The agent collects additional 2D observations directly from the selected real images without rendering a preview video.

After merging observations from both rounds, the solver performs one discrete update of existing instances. It then generates candidate instances along rays through observed regions that the projections leave uncovered. At each step, it adds the feasible candidate with the largest gain under Eq.~\eqref{eq:exact_iou_update} and updates the uncovered regions. This continues until the gain falls below a threshold or the number of additions reaches its limit.

\begin{figure}[t]
\centering
\includegraphics[width=0.90\linewidth]{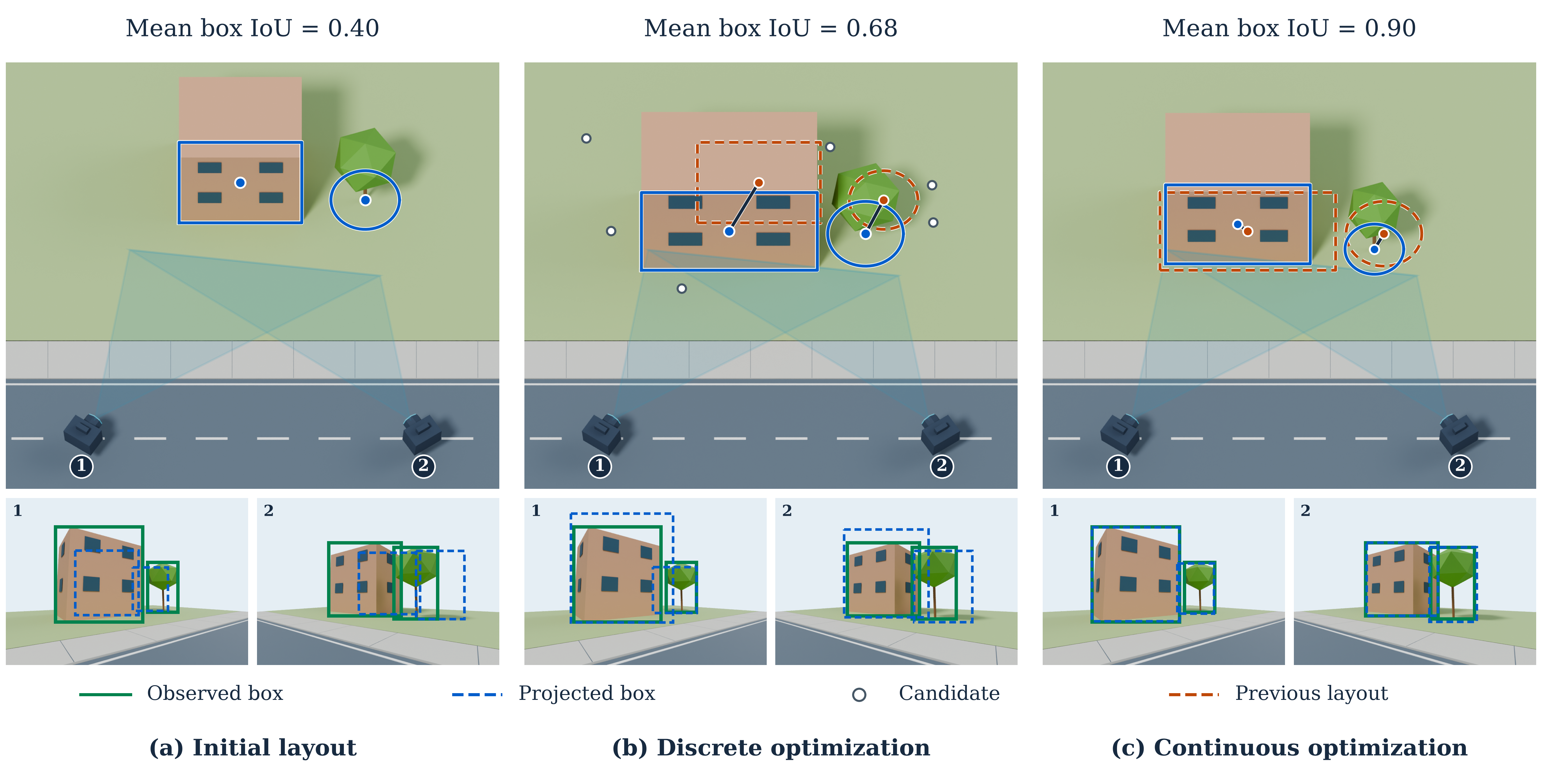}
\caption{Multi-view layout optimization. The top row shows the bird's-eye layout and two camera frusta. Solid blue lines, dashed orange lines, and open circles indicate the current layout, the previous layout, and candidate positions, respectively. The bottom row shows observed boxes (green) and projected boxes (blue) in two views during initialization, discrete optimization, and continuous refinement.}
\label{fig:coverage_stages}
\end{figure}

Once the set of instances is fixed, the solver holds the camera and instance orientations constant and performs a joint continuous optimization on the merged observations. It refines the ground-plane positions and dimensions of instances within each class to reduce discrete sampling error (Figure~\ref{fig:coverage_stages}). Hard rectangular boundaries cause discontinuous changes in pixel coverage. We therefore smooth a one-dimensional interval $[l,r]$ with the sigmoid function $\sigma$ and multiply the horizontal and vertical responses. For a projected box $[x_1,x_2]\times[y_1,y_2]$, the soft coverage at pixel $(x,y)$ is
\begin{equation}
\begin{aligned}
 \operatorname{Gate}(u;l,r)&=\sigma((u-l)/\tau)-\sigma((u-r)/\tau),\\
 \operatorname{SoftBox}(x,y)&=\operatorname{Gate}(x;x_1,x_2)\operatorname{Gate}(y;y_1,y_2).
\end{aligned}
\label{eq:soft_box}
\end{equation}
The temperature $\tau$ controls the width of the boundary transition. For all visible instances of a class in the same frame, we compute the probability that no instance covers a pixel and subtract it from one to obtain the soft union of projections,
\begin{equation}
 P_{\mathrm{projected}}(x,y)=1-\prod_i\bigl(1-\operatorname{SoftBox}_i(x,y)\bigr),
 \label{eq:noisy_or}
\end{equation}
where $i$ indexes instances. This formulation bounds coverage in overlapping regions within $[0,1]$ and couples instances through their shared coverage.

For each view, we sum $P_{\mathrm{projected}}$ inside and outside the observed region to obtain the soft intersection area $A_{\mathrm{intersection}}$ and excess area $A_{\mathrm{excess}}$, respectively. Summing $1-P_{\mathrm{projected}}$ inside the observed region gives the missing area $A_{\mathrm{missing}}$. We accumulate these three terms across views and minimize the weighted soft IoU loss
\begin{equation}
 \mathcal L_{\mathrm{refine}}=
 1-\frac{A_{\mathrm{intersection}}}
 {A_{\mathrm{intersection}}+\alpha A_{\mathrm{excess}}+\beta A_{\mathrm{missing}}}
 +\lambda\mathcal L_{\mathrm{offset}} .
 \label{eq:object_ba_loss}
\end{equation}
Here, $\alpha$ and $\beta$ control the penalties for excess and missing coverage, respectively. When both equal one, the denominator is the soft union area. The term $\mathcal L_{\mathrm{offset}}$ is the mean squared normalized change in parameters relative to the discrete solution, and $\lambda$ controls the penalty strength. The soft objective provides gradients, while the hard projection score in Eq.~\eqref{eq:view_consistency} determines acceptance. We write an update back to the scene code only if it passes the physical checks and does not decrease the hard score.

For long sequences, we divide the ego trajectory into overlapping windows and reconstruct each window in a shared world coordinate system. During fusion, we map observations back to their frame indices in the full sequence, resolve conflicting instances in overlapping regions by retaining those with stronger multi-view support, and refine positions and dimensions using observations from neighboring windows. Finally, we check static footprints against the regions swept by road users between consecutive frames over their complete trajectories and remove conflicting instances. The resulting static layout is shared across the full sequence.

The updated static instances, original road structure, and dynamic trajectories form the final scene code $\mathcal S_{\mathrm{final}}$. Each instance retains independently editable geometry and appearance attributes.

\subsection{Generative World Rendering and Counterfactual Interventions}
\label{sec:rendering}

Executing the optimized scene code $\mathcal S_{\mathrm{final}}$ reproduces the road layout, occlusion relationships, and relative motion of objects. Lightweight assets, however, struggle to reproduce materials, lighting, and environmental details in real footage. We therefore fine-tune a pretrained video generation model as a generative world renderer that synthesizes realistic driving videos from the geometry and motion of the 3D proxy.

We obtain paired training data directly from driving logs. We replay the scene along the recorded camera trajectory, update road user poses at each timestamp, and render a frame from the corresponding viewpoint. This yields a proxy video $V_{\mathrm{proxy}}$ aligned frame by frame with the recorded video $V_{\mathrm{real}}$. With the recorded video as supervision, we feed the entire proxy video, the first recorded frame, and a text description to the world renderer. The first frame provides the initial appearance, the text supplies additional scene semantics, and the proxy video specifies object positions, motion, and visibility in subsequent frames.

We train with a flow matching objective~\citep{lipman2023flow}. The video encoder maps real and proxy videos to the target latent $z_{\mathrm{real}}$ and the structural condition $z_{\mathrm{proxy}}$, respectively. We denote the first recorded frame and text description jointly by $c_{\mathrm{reference}}$. Given standard Gaussian noise $\epsilon$ and interpolation time $s\in[0,1]$, the velocity network $v_\phi$ with trainable parameters $\phi$ predicts the velocity from noise to the target latent.
\begin{equation}
\begin{aligned}
 z_s &=(1-s)\epsilon+s z_{\mathrm{real}},\\
 \mathcal L_{\mathrm{video}} &=
 \mathbb E\!\left[\left\|v_\phi(z_s,s,z_{\mathrm{proxy}},c_{\mathrm{reference}})
 -(z_{\mathrm{real}}-\epsilon)\right\|_2^2\right].
\end{aligned}
\label{eq:video_flow}
\end{equation}
The expectation is over training samples, noise, and interpolation time. This objective trains the world renderer to synthesize realistic driving videos under the spatial and temporal constraints supplied by the proxy video.

Given an intervention $u$, we update the specified variables in the world state $\mathcal W$ and reuse the rendering pipeline in Eq.~\eqref{eq:framework} to generate a counterfactual video. Primes denote the edited state and the corresponding videos.
\begin{equation}
\begin{aligned}
 \mathcal W' &= \operatorname{Edit}(\mathcal W,u),\\
 V'_{\mathrm{proxy}} &= \operatorname{Render}(\mathcal W'),\\
 V'_{\mathrm{generated}} &= \operatorname{WorldRenderer}(V'_{\mathrm{proxy}},I_{\mathrm{first}},c_{\mathrm{text}}).
\end{aligned}
\label{eq:counterfactual}
\end{equation}
Users can modify object layouts, appearance, or trajectories in the same scene program, change the camera viewpoint, or combine these edits. All edits use the same world renderer without retraining. We illustrate how such interventions affect the generated videos with three examples: viewpoint changes, ego lane changes, and vehicle cut-ins.

\section{Experiments}
\label{sec:exp}

We first compare video quality under different structural conditions and test whether optimizing the 3D layout improves spatial accuracy in generated videos with the world renderer held fixed. We then evaluate reconstruction gains and inference costs at each stage across datasets and MLLMs. Finally, we compare video quality with existing methods and assess the accuracy of counterfactual viewpoint and ego trajectory control.

\subsection{Experimental Setup and Evaluation Metrics}
\label{sec:metrics}

For the structural ablations and standard video generation benchmark, we fine-tune CodeDrive exclusively on paired proxy and real videos from the nuScenes training split~\citep{caesar2020nuscenes}. We evaluate all video generation experiments on the nuScenes validation split.

We freeze the pretrained MiniMax-H3 video backbone~\citep{minimax2026h3} and initialize the low-rank adapters using the control weights from SolarRenderer~\citep{fang2026solarrenderer}. We update only the rank-384 LoRA parameters $\phi$~\citep{hu2022lora} in the attention and feedforward layers. We train with AdamW~\citep{loshchilov2019adamw} at a learning rate of $2\times10^{-5}$ using BF16 mixed precision. The main experiments use clips of 124 consecutive frames at $832\times480$ resolution and 12\,Hz, with 30 sampling steps at inference. We train for 1,000 steps in the structural conditioning ablations and train the joint fine-tuning stage of the main experiments for 4,000 steps.

To assess reconstruction quality (Video-to-Proxy), we use a fixed set of 48 clips from each of the nuScenes and Waymo~\citep{sun2020waymo} validation sets. We sample 16 frames uniformly over time from each clip, giving 768 frames per dataset. Grounding DINO~\citep{liu2024groundingdino}, independent of the reconstruction pipeline, detects buildings and trees in real images to provide reference boxes solely for evaluation. We project the 3D scene code at the corresponding camera poses and exclude fully occluded instances. For each class in frame $t$, we take the union of projected boxes and the union of reference boxes separately, denoting them by $\mathrm{Proj}_t$ and $\mathrm{Ref}_t$. For each scene and class, we set $\mathrm{Inter} = \sum_t |\mathrm{Proj}_t \cap \mathrm{Ref}_t|$, $\mathrm{Pred} = \sum_t |\mathrm{Proj}_t|$, and $\mathrm{Ref} = \sum_t |\mathrm{Ref}_t|$, and compute
\begin{equation}
	\mathrm{BoxIoU} = \frac{\mathrm{Inter}}{\mathrm{Pred} + \mathrm{Ref} - \mathrm{Inter}}, \qquad
	\mathrm{Precision} = \frac{\mathrm{Inter}}{\mathrm{Pred}}, \qquad
	\mathrm{Recall} = \frac{\mathrm{Inter}}{\mathrm{Ref}}.
	\label{eq:box_metrics}
\end{equation}
For each class, we average each metric over clips with a nonzero denominator for that metric. We then give buildings and trees equal weight to obtain mBoxIoU, precision (P), and recall (R). P and R measure the area covered by the union of boxes within a class and cannot distinguish overlapping instances. The physical conflict rate (PCR) is the fraction of clips with a conflict. We count a clip as having a conflict if the merged footprint of a building encroaches on a lane or if a building or tree trunk overlaps an annotated road user beyond the tolerance in any frame.

To evaluate video generation quality (Proxy-to-Video), we measure visual appearance and local fidelity on 150 nuScenes validation scenes using frame-level FID~\citep{heusel2017fid}, video-level FVD-16~\citep{unterthiner2018fvd}, and vehicle FID computed on crops from projected annotated 3D boxes. To measure camera motion consistency, we use VGGT-Omega~\citep{wang2026vggtomega} to estimate camera poses from generated videos. After aligning each scene by a similarity transform, we compute the root mean squared absolute trajectory error (ATE, in meters) and mean absolute rotation angle error (ARE, in degrees). For local motion consistency, we compute relative pose error (RPE) between frames one second apart and report the root mean squared relative translation error (RPE-t, in meters) and mean relative rotation angle error (RPE-r, in degrees). All short-clip evaluations of CodeDrive use 12\,Hz video, skip frame 0, and evaluate frames 1--72. Each setting covers 10,800 frames, 600 non-overlapping 16-frame clips, and 1,998 pairs of vehicle crops.

\subsection{Effects of Structural Conditions and Proxy Layouts on Video Generation}
\label{sec:exp_proxy_ablation}

In the upper half of Table~\ref{tab:proxy_vs_hdmap}, replacing HD maps with RGB proxies reduces FVD-16 by 13.2\% and ATE from 0.190\,m to 0.168\,m. Rendering roadside objects and changes in their visibility provides cues about depth and relative camera motion throughout the clip.

\begin{table}[t]
    \centering
    \caption{Ablation of structural conditions on 150 nuScenes validation scenes. We train each model for 1,000 steps and evaluate it under the same 12\,Hz short-clip protocol.}
    \label{tab:proxy_vs_hdmap}
    \small
    \setlength{\tabcolsep}{5pt}
    \begin{tabular}{cccccc}
        \toprule
        Condition & FID $\downarrow$ & FVD-16 $\downarrow$ & Vehicle FID $\downarrow$ & ATE (m) $\downarrow$ & ARE ($^\circ$) $\downarrow$ \\
        \midrule
        \multicolumn{6}{@{}l}{Structural conditions} \\
        HD Map & 15.630 & 104.037 & 27.023 & 0.190 & 0.384 \\
        \textbf{RGB proxy} & \textbf{15.312} & \textbf{90.259} & \textbf{26.660} & \textbf{0.168} & \textbf{0.362} \\
        \midrule
        \multicolumn{6}{@{}l}{Proxy rendering styles} \\
        \textbf{RGB proxy} & \textbf{13.095} & \textbf{90.808} & \textbf{25.716} & 0.162 & 0.385 \\
        Color-coded depth & 13.444 & 100.256 & 26.334 & \textbf{0.156} & 0.376 \\
        Untextured mesh & 13.259 & 92.353 & 26.411 & 0.158 & \textbf{0.372} \\
        \bottomrule
    \end{tabular}
\end{table}

The lower half of Table~\ref{tab:proxy_vs_hdmap} compares three rendering styles with the same model, first frame, and time window. Color-coded depth yields the lowest translation error and untextured meshes the lowest rotation error. RGB proxies give the lowest FID, FVD-16, and vehicle FID. Color cues may help distinguish adjacent objects with similar silhouettes. We use RGB proxies for their consistent advantage in both full-frame and vehicle appearance.

With the RGB rendering style fixed, does more accurate 3D layout estimation further improve generated videos? We hold the world renderer, first recorded frame, text, and random seed fixed and vary the layouts of buildings and trees within each scene. We compare the initial fit with the full reconstruction after optimization and include two additional controls with strong perturbations or all buildings and trees removed.

\begin{table}[htbp]
    \centering
    \caption{Proxy layout quality and video generation quality. All four settings use the world renderer jointly trained on nuScenes and nuPlan and the same 48 nuScenes validation clips.}
    \label{tab:proxy_quality}
    \small
    \setlength{\tabcolsep}{4pt}
    \begin{tabular}{@{}ccccccc@{}}
        \toprule
        & Proxy layout & \multicolumn{3}{c}{Generated video} & \multicolumn{2}{c}{Local LPIPS $\downarrow$} \\
        \cmidrule(lr){2-2}\cmidrule(lr){3-5}\cmidrule(l){6-7}
        Layout & mBoxIoU $\uparrow$ & Building IoU $\uparrow$ & Tree IoU $\uparrow$ & mBoxIoU $\uparrow$ & Buildings & Trees \\
        \midrule
        \textbf{Full reconstruction} & \textbf{55.69} & \textbf{65.83} & \textbf{59.92} & \textbf{62.88} & \textbf{0.3450} & \textbf{0.3597} \\
        Initial fit & 43.99 & 65.50 & 58.49 & 62.00 & 0.3502 & 0.3615 \\
        Strong perturbation & 40.35 & 63.54 & 57.90 & 60.72 & 0.3497 & 0.3638 \\
        No buildings or trees & 0.00 & 59.22 & 57.52 & 58.37 & 0.3582 & 0.3692 \\
        \bottomrule
    \end{tabular}
    \par\smallskip
    \begin{minipage}{\linewidth}
    \footnotesize
    IoU is reported as a percentage. We evaluate projected boxes in proxy layouts and detected boxes in generated videos against detections in real footage. We compute local LPIPS~\citep{zhang2018lpips} within the union of real-image detection boxes for each class. For strong perturbations, we remove each instance with probability 30\%, perturb the horizontal positions of the remaining instances (standard deviation of 5\,m per axis), and apply random scaling (0.7--1.3 times the original size).
    \end{minipage}
\end{table}

Table~\ref{tab:proxy_quality} shows that large layout changes have a clearer effect on generated videos. Relative to the full reconstruction, strong perturbations and removing buildings and trees reduce generated mBoxIoU by 2.16 and 4.51 percentage points, respectively. Retaining roadside objects helps reproduce the spatial layout observed in the original footage.

\subsection{Reconstruction Ablations for High-Quality Code-Based Proxies}
\label{sec:exp_recon}

\subsubsection{Reconstruction Performance Across Datasets}
\label{sec:recon_stage_ablation}

To assess how the choice of 3D parameter estimation method affects reconstruction accuracy and inference cost, we compare direct editing by DeepSeek~\citep{deepseekvision} with our geometric optimization pipeline on 48 clips each from nuScenes and Waymo. Both methods start from the same fitted layout and use the same model and two rounds of real images, with 12 frames per round. In direct editing, the model specifies 3D object additions, deletions, and parameter updates. In our method, it provides 2D observations, and the solver estimates the 3D layout using cross-view geometric constraints.

\begin{table}[htbp]
    \centering
    \caption{Reconstruction with fixed initial layouts and recorded viewpoints. Buildings and Trees report projected box IoU by class. P and R are precision and recall averaged over both classes. Scores are percentages. $\Delta$ is the mBoxIoU gain in percentage points over the preceding round, computed before rounding and relative to the initial fit in the first round. Tokens (K) gives cumulative input and output tokens per clip in thousands, including initial planning and retries with recorded usage.}
    \label{tab:cross_dataset_recon}
    \small
    \setlength{\tabcolsep}{3pt}
    \begin{tabular}{@{}ccccccccc@{}}
    \toprule
    Dataset & Method & Buildings $\uparrow$ & Trees $\uparrow$ & mBoxIoU $\uparrow$ & $\Delta$ & P $\uparrow$ & R $\uparrow$ & Tokens (K) $\downarrow$ \\
    \midrule
    nuScenes & Initial fit & 54.72 & 37.27 & 45.99 & -- & 55.83 & 72.05 & 31.38 \\
     & Direct edit (1 round) & 55.66 & 42.93 & 49.29 & $+3.30$ & 59.90 & 72.86 & 89.01 \\
     & Direct edit (2 rounds) & 55.83 & 45.47 & 50.65 & $+1.36$ & 62.58 & 72.77 & 142.12 \\
     & \textbf{Full method} & \textbf{61.09} & \textbf{55.08} & \textbf{58.08} & -- & \textbf{70.93} & \textbf{74.84} & 77.97 \\
    \midrule
    Waymo & Initial fit & 48.16 & 37.58 & 42.87 & -- & 54.10 & 71.69 & 31.39 \\
     & Direct edit (1 round) & 48.55 & 41.74 & 45.14 & $+2.28$ & 57.44 & 70.59 & 89.14 \\
     & Direct edit (2 rounds) & 49.06 & 43.37 & 46.21 & $+1.07$ & 59.67 & 70.26 & 143.77 \\
     & \textbf{Full method} & \textbf{55.74} & \textbf{53.77} & \textbf{54.76} & -- & \textbf{68.97} & \textbf{71.91} & 77.41 \\
    \bottomrule
    \end{tabular}
    \par\smallskip
    {\footnotesize The physical conflict rate (PCR) is 0.00\% for all settings on both datasets.}
\end{table}

Table~\ref{tab:cross_dataset_recon} shows diminishing returns from direct editing. The second round costs almost as many tokens as the first, yet its mBoxIoU gain falls from 3.30 to 1.36 percentage points on nuScenes and from 2.28 to 1.07 on Waymo. CodeDrive outperforms two rounds of direct editing by 7.43 and 8.54 percentage points, respectively, while using over 45\% fewer tokens on each dataset.

The solver reuses the same 2D observations to test whether a candidate layout explains multiple views. It can adjust object positions and sizes repeatedly without asking the model to predict new 3D parameters at each step. This comparison covers the complete pipelines. Appendix~\ref{app:direct_edit} gives the editing protocol and paired analysis.

\begin{figure}[tbp]
\centering
\small
\begin{tabular}{@{}c@{\hspace{0.012\linewidth}}c@{}}
\includegraphics[width=0.441\linewidth,trim=0 0 1920bp 0,clip]{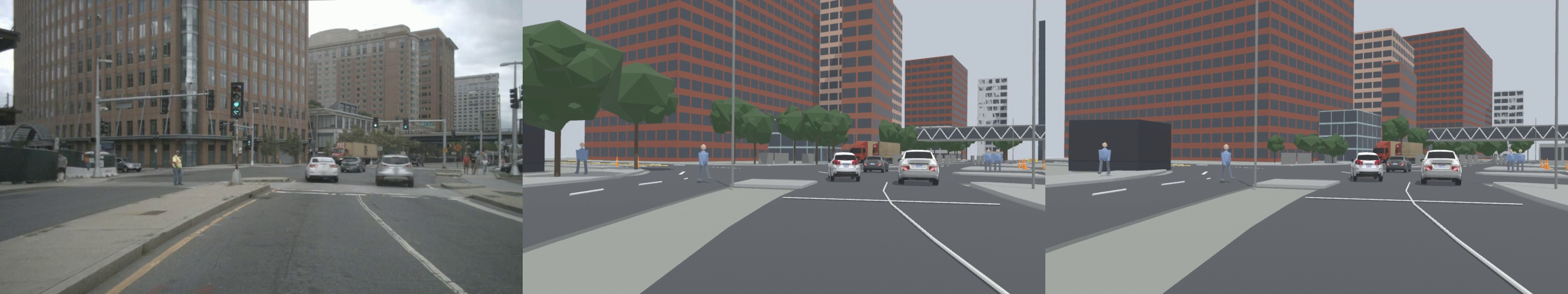} &
\includegraphics[width=0.441\linewidth]{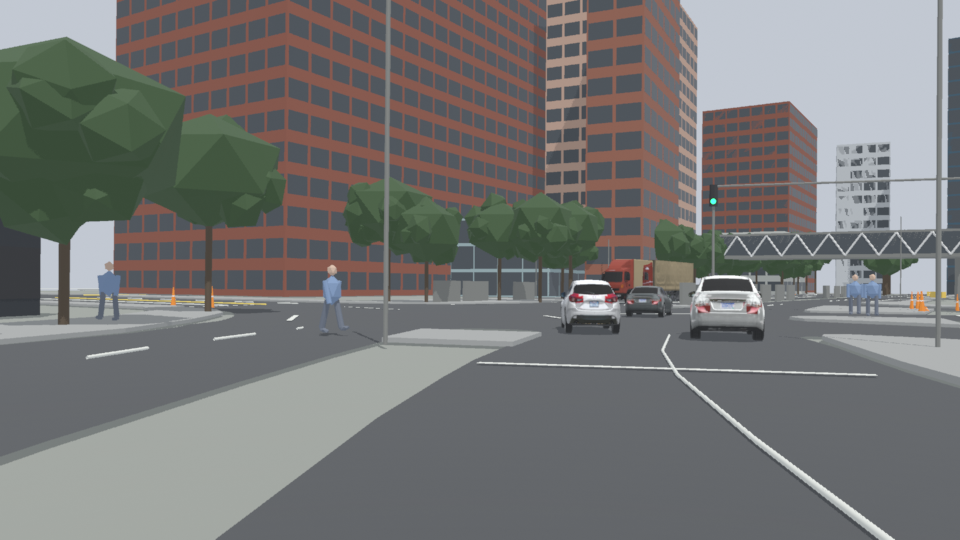}\\
(a) Real image & (b) Initial fit \\[3pt]
\includegraphics[width=0.441\linewidth]{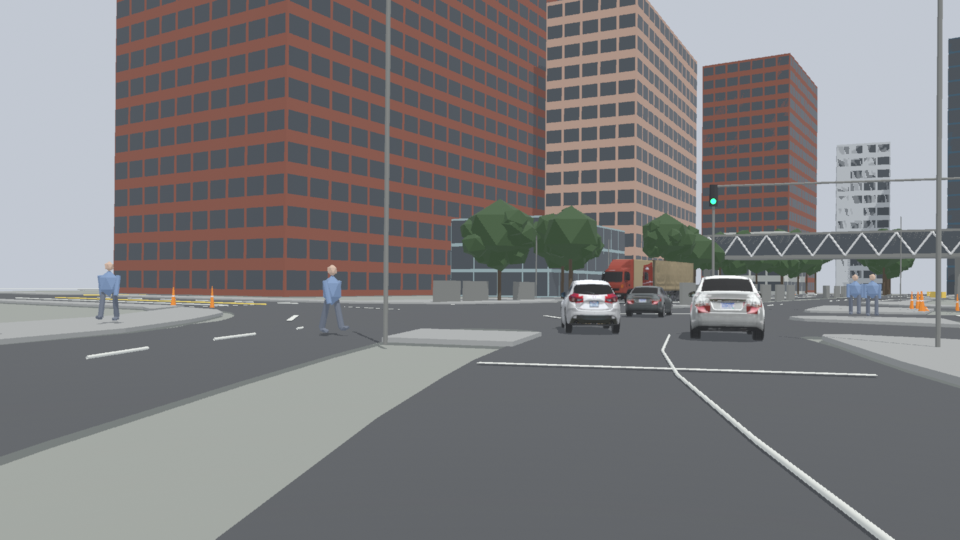} &
\includegraphics[width=0.441\linewidth]{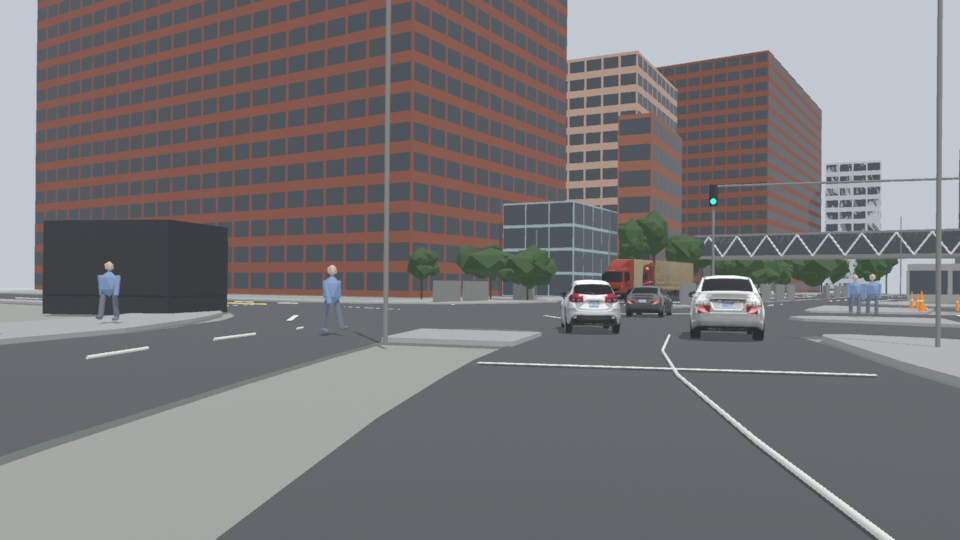}\\
(c) Two rounds of direct editing by DeepSeek & (d) CodeDrive
\end{tabular}
\caption{Layout comparison at frame index 12 of nuScenes clip \texttt{scene\_027}. Both methods start from (b) and use the same recorded views in both rounds. All three proxies share the same camera, roads, and road user trajectories. Under the 16-frame protocol in Table~\ref{tab:cross_dataset_recon}, clip-level mBoxIoU for (b)--(d) is 54.92\%, 59.39\%, and 69.16\%, respectively.}
\label{fig:scene027_edit}
\end{figure}

Figure~\ref{fig:scene027_edit} illustrates how the two methods revise the same initial layout. The initial fit places several large trees on the left side of the intersection that are absent from the recording. Both methods reduce these occlusions. Direct editing leaves a noticeable gap between the building on the left and the image boundary. Geometric optimization further adjusts the projected extent of the buildings, bringing the coverage of the left facade and the distant roofline closer to the recorded view.

\subsubsection{Stage-by-Stage Reconstruction with Different Multimodal Models}
\label{sec:cross_model_recon}

To test how the solver handles observations from different models, we compare Qwen3.5-9B~\citep{qwen2026qwen35}, DeepSeek, and Codex~\citep{openai2025codex} for planning and 2D observation on the same 48 nuScenes clips. We hold the cameras, depth estimates, maps, and solver fixed. Each stage measures the combined effect of its observations and optimization steps.

\begin{table}[htbp]
    \centering
    \caption{Stage-by-stage reconstruction with different models on the same 48 clips. The first three scores are percentages. $\Delta$ gives the change in mBoxIoU in percentage points from the preceding row, computed before rounding. The first row of each group shows the initial geometric fit.}
    \label{tab:cross_model_recon}
    \small
    \setlength{\tabcolsep}{4pt}
    \begin{tabular}{ccccccccc}
    \toprule
    Model & Discrete & Review & Gap filling & Refine & Building IoU & Tree IoU & mBoxIoU & $\Delta$ \\
    \midrule
    Qwen3.5-9B &  &  &  &  & 28.81 & 16.31 & 22.56 & --- \\
     & $\checkmark$ &  &  &  & 37.33 & 17.97 & 27.65 & +5.09 \\
     & $\checkmark$ & $\checkmark$ &  &  & 38.35 & 19.58 & 28.97 & +1.32 \\
     & $\checkmark$ & $\checkmark$ & $\checkmark$ &  & \textbf{45.05} & 26.34 & \textbf{35.70} & +6.73 \\
     & $\checkmark$ & $\checkmark$ & $\checkmark$ & $\checkmark$ & 44.90 & \textbf{26.51} & \textbf{35.70} & +0.01 \\
    \midrule
    DeepSeek &  &  &  &  & 54.72 & 37.27 & 45.99 & --- \\
     & $\checkmark$ &  &  &  & 58.52 & 48.30 & 53.41 & +7.41 \\
     & $\checkmark$ & $\checkmark$ &  &  & 59.70 & 50.08 & 54.89 & +1.48 \\
     & $\checkmark$ & $\checkmark$ & $\checkmark$ &  & 60.47 & 54.02 & 57.25 & +2.36 \\
     & $\checkmark$ & $\checkmark$ & $\checkmark$ & $\checkmark$ & \textbf{61.09} & \textbf{55.08} & \textbf{58.08} & +0.84 \\
    \midrule
    Codex$^{\dagger}$ &  &  &  &  & 53.89 & 39.45 & 46.67 & --- \\
     & $\checkmark$ &  &  &  & 58.50 & 52.81 & 55.65 & +8.99 \\
     & $\checkmark$ & $\checkmark$ &  &  & 58.43 & 54.20 & 56.32 & +0.66 \\
     & $\checkmark$ & $\checkmark$ & $\checkmark$ &  & 59.70 & 56.49 & 58.10 & +1.78 \\
     & $\checkmark$ & $\checkmark$ & $\checkmark$ & $\checkmark$ & \textbf{60.09} & \textbf{57.76} & \textbf{58.93} & +0.83 \\
    \bottomrule
    \end{tabular}
    \par\smallskip
    \begin{minipage}{0.96\linewidth}\footnotesize
    $^{\dagger}$Interactive multi-scene evaluation protocol; see Appendix~\ref{app:cross_model} for details.
    \end{minipage}
\end{table}

In Table~\ref{tab:cross_model_recon}, all three models gain more than 12 mBoxIoU points over their initial fits. Filling gaps contributes the largest gain for Qwen3.5-9B, whereas independent observations and discrete optimization contribute the most for DeepSeek and Codex. Active review and refitting improve all three results, suggesting that the same solver can use additional observations from different models to correct the layout. Appendix~\ref{app:cross_model} compares refinement losses and reports held-out views.

\subsection{Video Generation Compared with Baselines}
\label{sec:video_exp}

We evaluate CodeDrive, HorizonDrive~\citep{zhang2026horizondrive}, and MagicDrive-V2~\citep{gao2025magicdrivev2} on 150 clips from the nuScenes validation set. For this comparison, we fine-tune CodeDrive on driving scenes from nuScenes alone. For reference, we also include published results for DriveDreamer~\citep{wang2024drivedreamer}, Panacea~\citep{wen2024panacea}, and DreamForge~\citep{mei2024dreamforge}. We evaluate MiniMax-H3 (H3) without driving-specific fine-tuning using either an HD map with 3D boxes or a Blender proxy rendered from scene code. Both settings use the same real first frame and seed, with prompts tailored to each condition.

\begin{table}[htbp]
    \centering
    \caption{Video generation on the nuScenes validation set. Lower is better for all metrics. Translation errors are in meters and rotation errors in degrees. The time interval for RPE is approximately 1\,s. A dash in the dataset column indicates no driving-specific fine-tuning.}
    \label{tab:video_baselines}
    \footnotesize
    \setlength{\tabcolsep}{2.4pt}
    \begin{tabular*}{\linewidth}{@{\extracolsep{\fill}}cccccccccc@{}}
        \toprule
        Method & Frames & FID & FVD & Vehicle FID & ATE & ARE & RPE-t & RPE-r & Training data \\
        \midrule
        DriveDreamer & 8 & 14.90 & 340.80 & -- & -- & -- & -- & -- & nuScenes \\
        Panacea & 8 & 16.90 & 139.00 & -- & -- & -- & -- & -- & nuScenes \\
        DreamForge & 16 & 14.61 & 103.61 & -- & -- & -- & -- & -- & nuScenes \\
        \midrule
        HorizonDrive & 72 & 13.953 & 96.033 & 24.591 & 0.168 & 0.564 & 0.208 & 0.421 & nuScenes + private data \\
        H3 + HD Map + Box & 72 & 17.500 & 149.751 & 44.251 & 0.611 & 2.312 & 0.707 & 1.866 & \textemdash \\
        H3 + Blender Proxy & 72 & 15.786 & 137.940 & 38.220 & 0.535 & 2.252 & 0.623 & 1.836 & \textemdash \\
        \textbf{CodeDrive (Ours)} & 72 & \textbf{11.004} & \textbf{69.538} & \textbf{22.930} & \textbf{0.122} & \textbf{0.309} & \textbf{0.158} & \textbf{0.261} & nuScenes \\
        \midrule
        HorizonDrive & 120 & 14.672 & 98.818 & 24.135 & 0.333 & 0.781 & 0.296 & 0.406 & nuScenes + private data \\
        MagicDrive-V2 & 120 & 30.187 & 197.093 & 48.866 & 0.868 & 0.919 & 0.860 & 0.644 & nuScenes \\
        H3 + HD Map + Box & 120 & 15.741 & 137.603 & 48.655 & 1.296 & 3.265 & 1.069 & 1.882 & \textemdash \\
        H3 + Blender Proxy & 120 & 14.530 & 129.817 & 40.216 & 1.480 & 3.186 & 1.049 & 1.803 & \textemdash \\
        \textbf{CodeDrive (Ours)} & 120 & \textbf{10.280} & \textbf{58.842} & \textbf{22.769} & \textbf{0.224} & \textbf{0.392} & \textbf{0.218} & \textbf{0.254} & nuScenes \\
        \bottomrule
    \end{tabular*}

\end{table}

We define two evaluation windows on the 12\,Hz source sequences from nuScenes, one spanning 72 frames (6 seconds) and the other 120 frames (10 seconds). Using zero-based indexing, we skip the 11 conditioning frames for HorizonDrive and start evaluation at frame 11. For CodeDrive, MagicDrive-V2, and both H3 variants, evaluation starts at frame 1. Videos within each group thus have the same evaluation duration, with a 10-frame offset in start times. For long clips, we evaluate poses and vehicles within frames 12--119, which all five methods share. We uniformly sample 96 timestamps for poses and 8 for vehicles, using identical timestamps across methods for each evaluation. For long clips, we compute RPE over 10 sampling steps, or approximately one second.

As Table~\ref{tab:video_baselines} shows, CodeDrive achieves lower FVD-16 and pose errors than HorizonDrive in both duration-matched comparisons. At the shared timestamps for long clips, CodeDrive achieves an ATE of 0.224\,m, compared with 0.333\,m for HorizonDrive and 0.868\,m for MagicDrive-V2. We render every proxy frame from the same scene along the camera trajectory. Together with the structural conditioning ablation, these results suggest that object displacements in the proxy video provide a continuous motion reference for the generative model. In both windows, zero-shot H3 achieves lower FID, FVD-16, and vehicle FID with the Blender proxy rendered from scene code than with the HD map and 3D boxes. Compared with H3 + Blender Proxy, CodeDrive achieves lower FVD-16 and trajectory errors in both windows, suggesting that the trained renderer follows the camera motion in the proxy video more closely.

\subsection{Counterfactual Viewpoint and Ego Trajectory Control}
\label{sec:counterfactual_camera}

For the counterfactual experiments, we use CodeDrive jointly fine-tuned on nuScenes and nuPlan~\citep{caesar2021nuplan} and again evaluate on the nuScenes validation set. We test whether the generated videos follow prescribed 3D motion under two interventions. The first changes only the viewpoint, and the second changes the ego vehicle's trajectory. All methods use the same scenes, time windows, and target trajectories. We translate each intervention into the conditioning inputs supported by each method. We estimate camera poses from generated videos with VGGT-Omega and use the edited camera trajectory as the reference. Over frames 1--123 of each 12\,Hz video, we align positions with a similarity transform and orientations separately with a rotation. We compute relative pose errors at one-second intervals and average each metric with equal weight per scene.

We first fix the trajectories of the ego vehicle and all other road users in 150 nuScenes validation scenes. Over the first 5 seconds, the camera gradually rises 5\,m and moves 14\,m backward relative to the original viewpoint as its pitch changes to $-15^\circ$. It then follows the ego vehicle at this fixed relative pose. To measure the magnitude of the viewpoint change, we separately compute the mean absolute errors in elevation, backward displacement, and pitch. Appendix~\ref{app:camera_scale} describes the scale calibration procedure.

\begin{table}[htbp]
    \centering
    \caption{Elevated viewpoint control on nuScenes. We evaluate trajectory and pitch errors on all 150 scenes and elevation and backward displacement errors on the same 78 scenes that meet the scale calibration criteria. Distances are in meters and angles in degrees. Lower is better for all metrics.}
    \label{tab:counterfactual_camera}
    \small
    \setlength{\tabcolsep}{4pt}
    \begin{tabular}{@{}cccccccc@{}}
        \toprule
        & \multicolumn{4}{c}{Trajectory errors} & \multicolumn{3}{c}{Edit parameter MAE} \\
        \cmidrule(lr){2-5}\cmidrule(l){6-8}
        Method & ATE & ARE & RPE-t & RPE-r & Elevation & Backward shift & Pitch \\
        \midrule
        HorizonDrive & 2.913 & 3.976 & 2.111 & 1.630 & 5.289 & 15.949 & 5.948 \\
        MagicDrive-V2 & 3.425 & 5.435 & 2.580 & 2.453 & 5.238 & 17.572 & 11.653 \\
        \textbf{CodeDrive} & \textbf{0.290} & \textbf{0.545} & \textbf{0.241} & \textbf{0.310} & \textbf{0.556} & \textbf{1.308} & \textbf{0.904} \\
        \bottomrule
    \end{tabular}
\end{table}

\begin{figure}[htbp]
    \centering
    \setlength{\tabcolsep}{0.0015\linewidth}
    \footnotesize
    \begin{tabular}{@{}ccccc@{}}
    Time & 1\,s & 3\,s & 5\,s & 9\,s \\[2pt]
    \makebox[0.134\linewidth]{Original} &
    \raisebox{-0.45\height}{\includegraphics[width=0.212\linewidth]{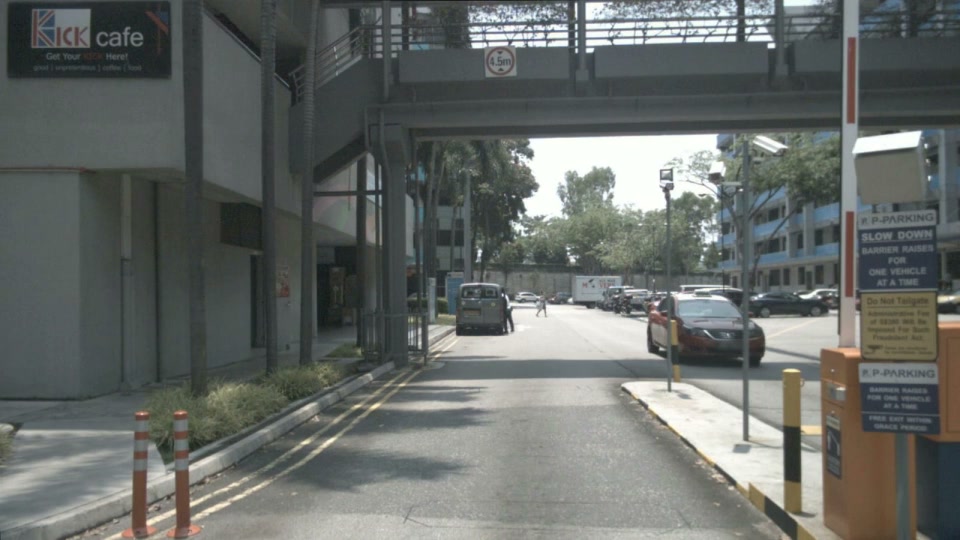}} &
    \raisebox{-0.45\height}{\includegraphics[width=0.212\linewidth]{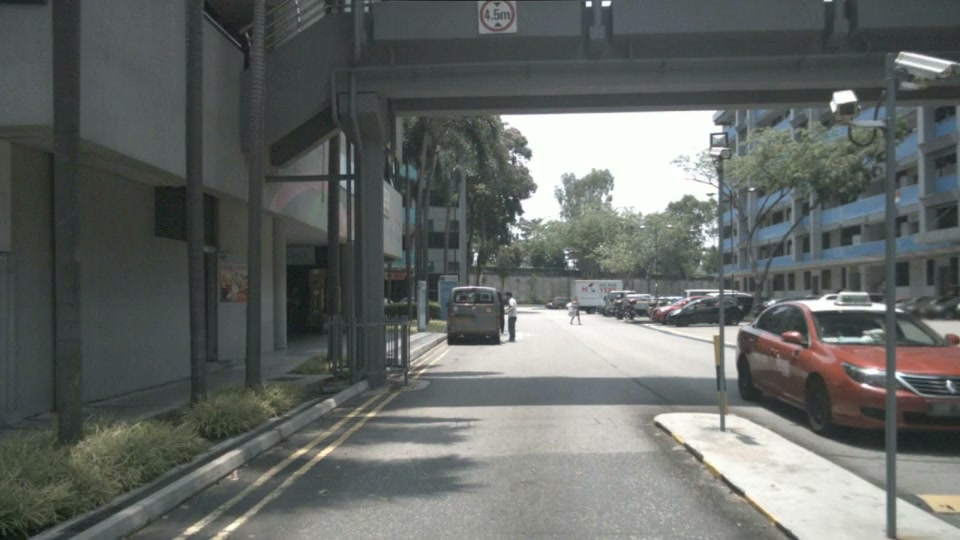}} &
    \raisebox{-0.45\height}{\includegraphics[width=0.212\linewidth]{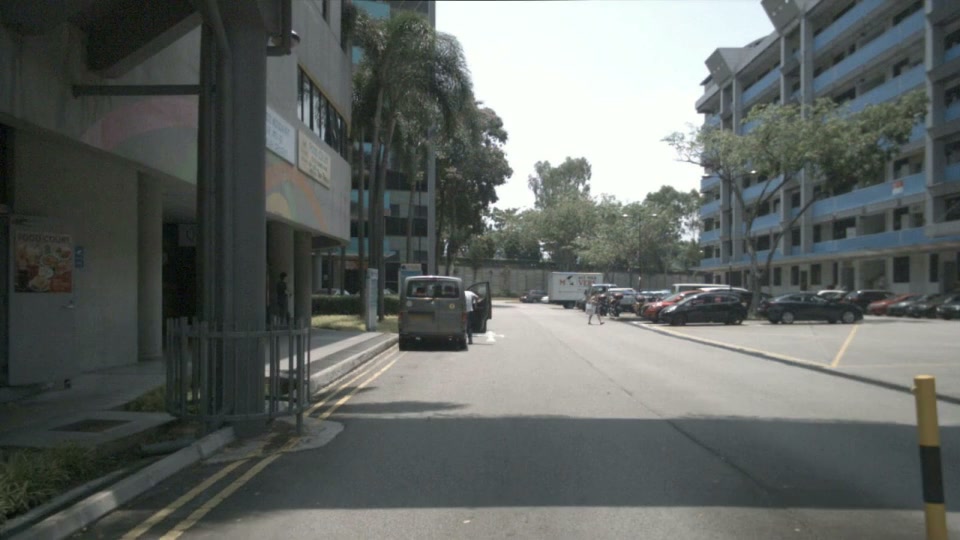}} &
    \raisebox{-0.45\height}{\includegraphics[width=0.212\linewidth]{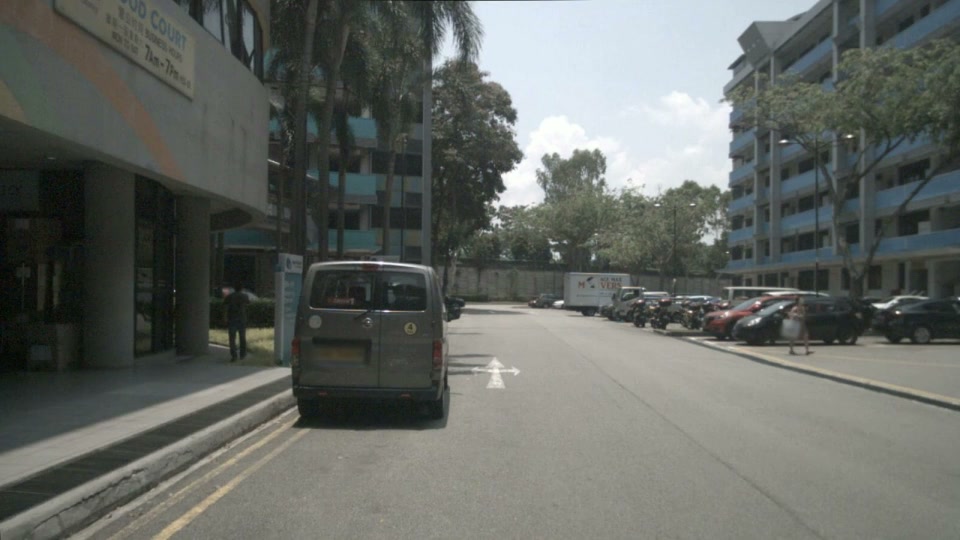}} \\[1pt]
    \makebox[0.134\linewidth]{HorizonDrive} &
    \raisebox{-0.45\height}{\includegraphics[width=0.212\linewidth]{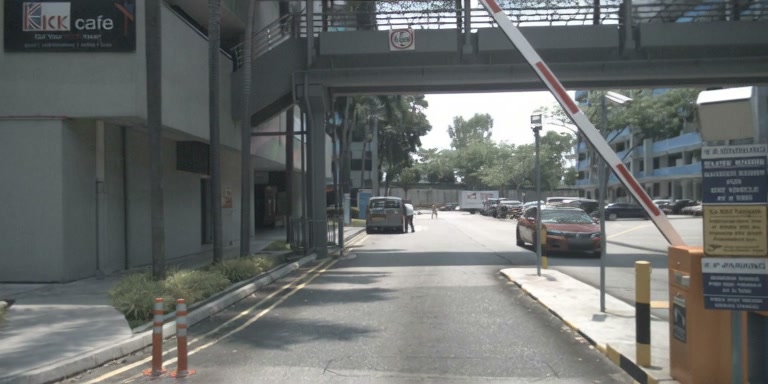}} &
    \raisebox{-0.45\height}{\includegraphics[width=0.212\linewidth]{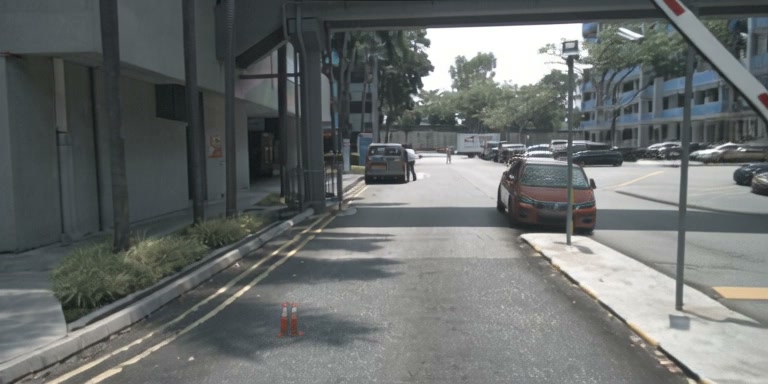}} &
    \raisebox{-0.45\height}{\includegraphics[width=0.212\linewidth]{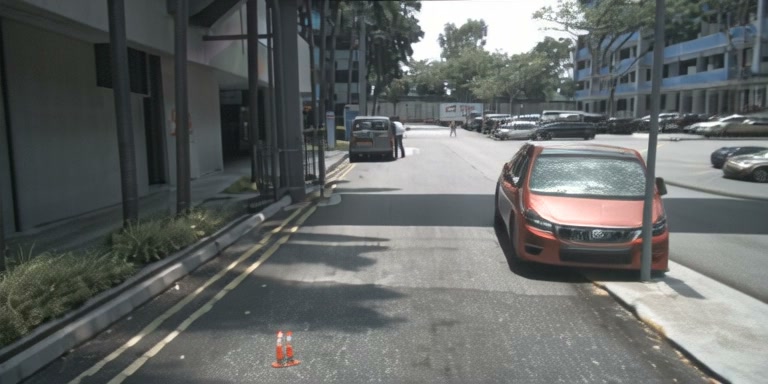}} &
    \raisebox{-0.45\height}{\includegraphics[width=0.212\linewidth]{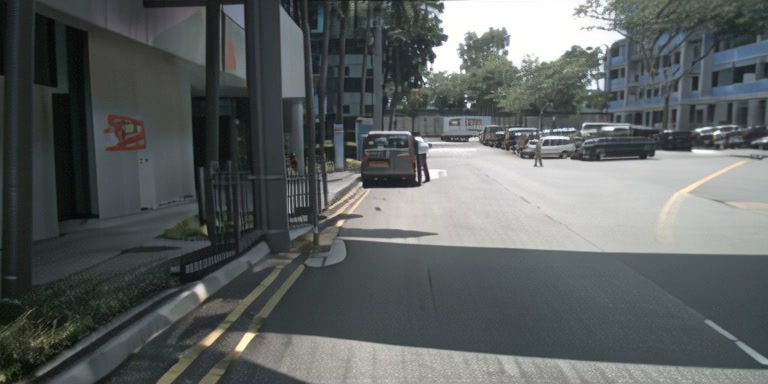}} \\[1pt]
    \makebox[0.134\linewidth]{MagicDrive-V2} &
    \raisebox{-0.45\height}{\includegraphics[width=0.212\linewidth]{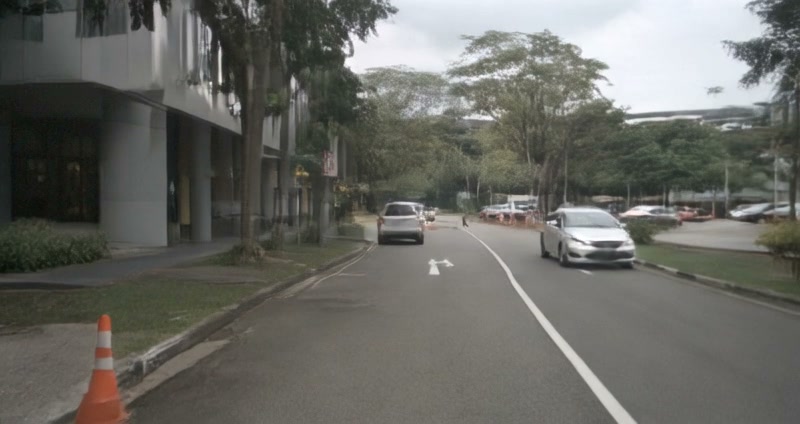}} &
    \raisebox{-0.45\height}{\includegraphics[width=0.212\linewidth]{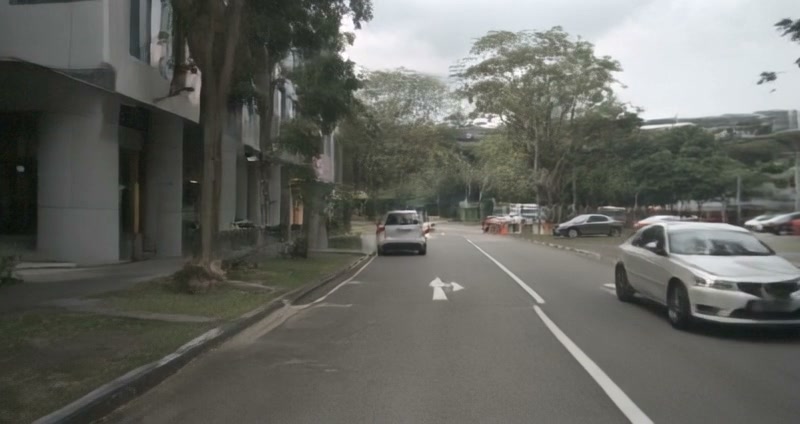}} &
    \raisebox{-0.45\height}{\includegraphics[width=0.212\linewidth]{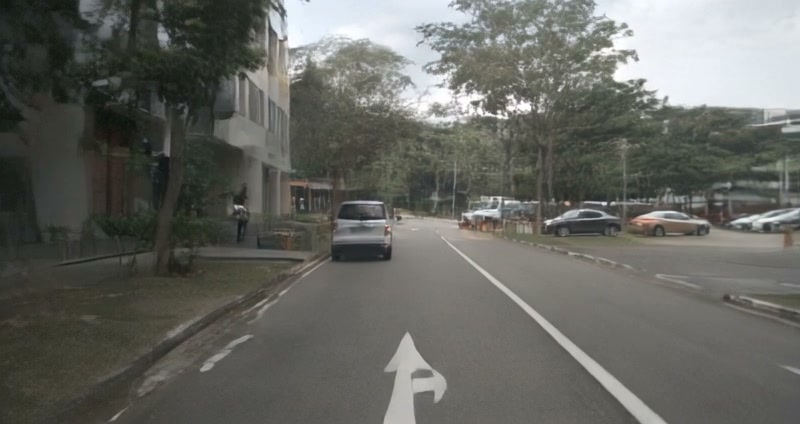}} &
    \raisebox{-0.45\height}{\includegraphics[width=0.212\linewidth]{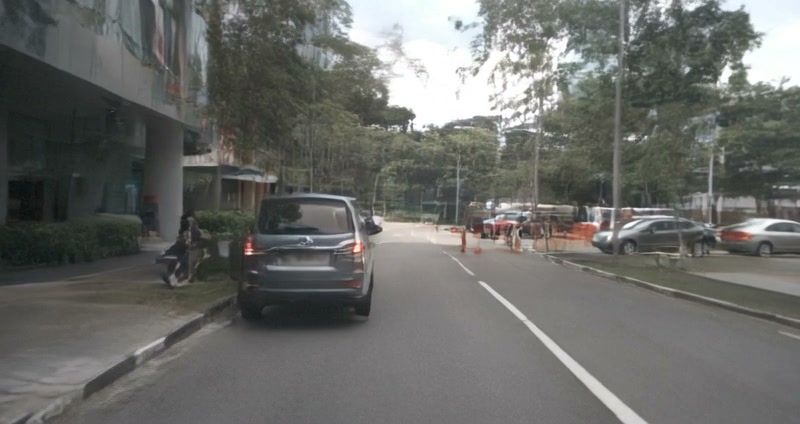}} \\[1pt]
    \makebox[0.134\linewidth]{\textbf{CodeDrive}} &
    \raisebox{-0.45\height}{\includegraphics[width=0.212\linewidth]{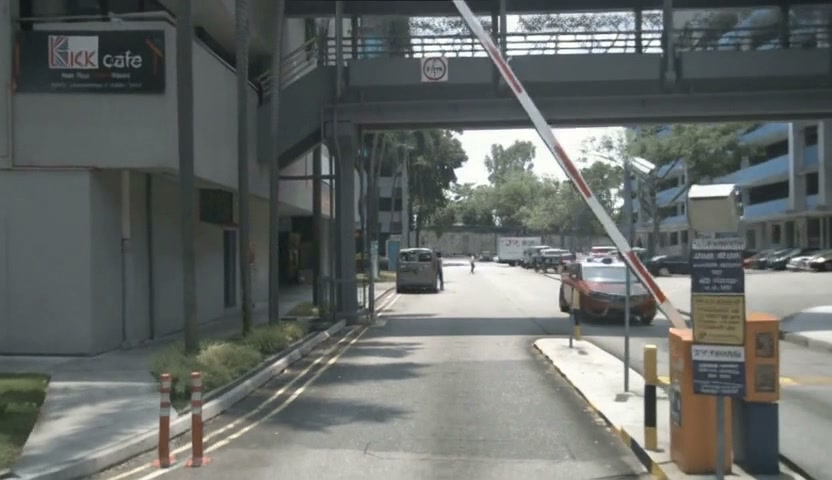}} &
    \raisebox{-0.45\height}{\includegraphics[width=0.212\linewidth]{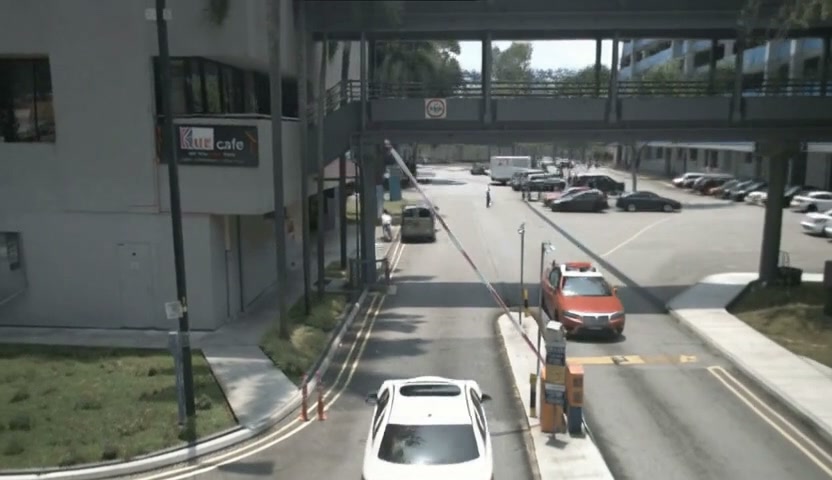}} &
    \raisebox{-0.45\height}{\includegraphics[width=0.212\linewidth]{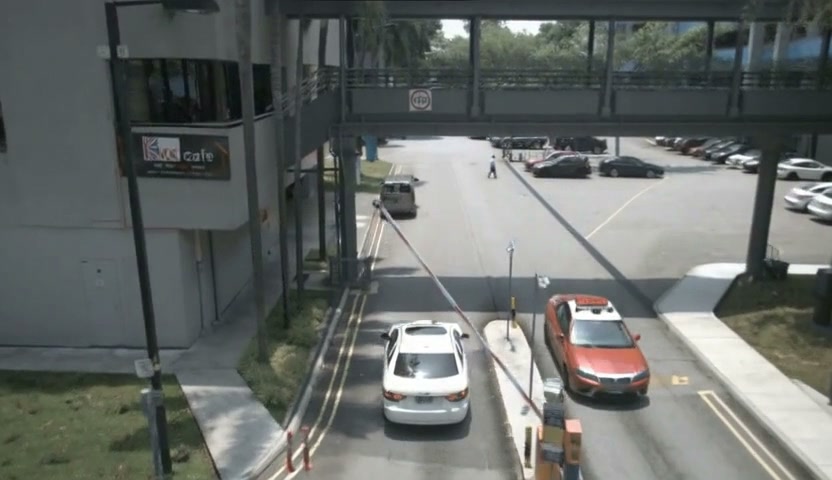}} &
    \raisebox{-0.45\height}{\includegraphics[width=0.212\linewidth]{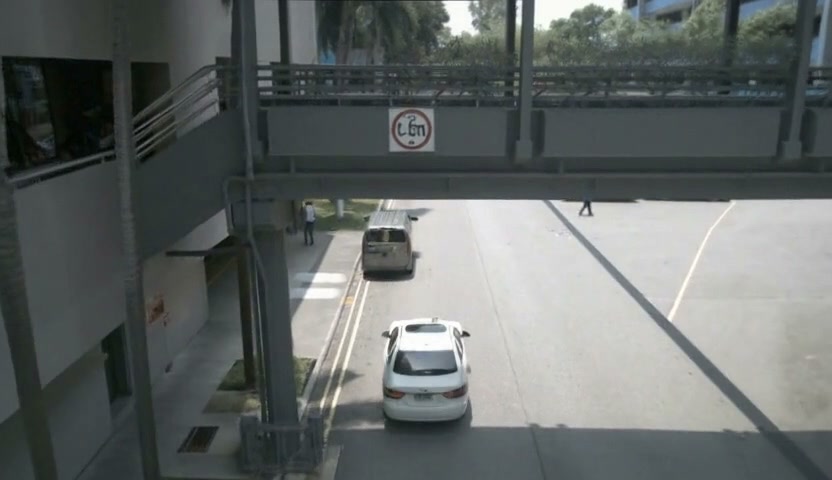}}
    \end{tabular}
    \caption{Elevated viewpoint control in \texttt{scene\_132}. The top row shows the original camera view. Over the first 5 seconds, the target camera rises 5\,m, moves 14\,m backward, and tilts to $-15^\circ$. It then follows the ego vehicle at this relative pose.}
    \label{fig:counterfactual_camera}
\end{figure}

Table~\ref{tab:counterfactual_camera} shows that CodeDrive follows the camera trajectory and closely reproduces the requested viewpoint change. For a target elevation increase of 5\,m, CodeDrive achieves a mean absolute error of 0.556\,m on the 78 scenes that meet the scale calibration criteria. Both baselines exceed 5\,m of error. Rendering the scene again after changing the camera pose directly reveals which objects are visible from the new viewpoint and how they occlude one another. For example, at 5 seconds in Figure~\ref{fig:counterfactual_camera}, the elevated view shows the ego vehicle and the red vehicle to its right.

We next select 48 nuScenes validation clips that satisfy road boundary and collision constraints and construct 24 left and 24 right lane changes for the ego vehicle. We apply a smooth lateral offset to the recorded path, shifting the vehicle by 2.8--3.5\,m over 6 seconds. The camera turns and moves with the ego vehicle, while the static layout and the trajectories of other road users remain fixed.

\begin{table}[htbp]
    \centering
    \caption{Trajectory tracking errors for ego lane changes on nuScenes. We evaluate all methods on the same 48 clips. Lower is better for all metrics.}
    \label{tab:counterfactual_ego}
    \small
    \begin{tabular}{@{}ccccc@{}}
        \toprule
        Method & ATE (m) & ARE ($^\circ$) & RPE-t (m) & RPE-r ($^\circ$) \\
        \midrule
        HorizonDrive & 0.522 & 0.922 & 0.439 & 0.422 \\
        MagicDrive-V2 & 1.062 & 1.055 & 0.944 & 0.679 \\
        \textbf{CodeDrive} & \textbf{0.273} & \textbf{0.290} & \textbf{0.246} & \textbf{0.223} \\
        \bottomrule
    \end{tabular}
\end{table}

As shown in Table~\ref{tab:counterfactual_ego}, CodeDrive reduces ATE and ARE by 47.7\% and 68.6\%, respectively, relative to HorizonDrive. It also achieves lower relative pose errors at one-second intervals. The generated viewpoint thus follows the target trajectory more closely both along the full path and through local changes in heading. During a lane change, the camera translates and rotates with the ego vehicle. The relative motion of lane markings and roadside objects in the proxy video provides a frame-by-frame reference for both movements.

\begin{figure}[htbp]
    \centering
    \setlength{\tabcolsep}{0.0015\linewidth}
    \footnotesize
    \begin{tabular}{@{}ccccc@{}}
    \multicolumn{5}{c}{\textbf{(a) Ego vehicle changes lanes to the left}} \\[1pt]
    Time & 1\,s & 2.5\,s & 4\,s & 8\,s \\[2pt]
    \makebox[0.134\linewidth]{Original} &
    \raisebox{-0.45\height}{\includegraphics[width=0.212\linewidth]{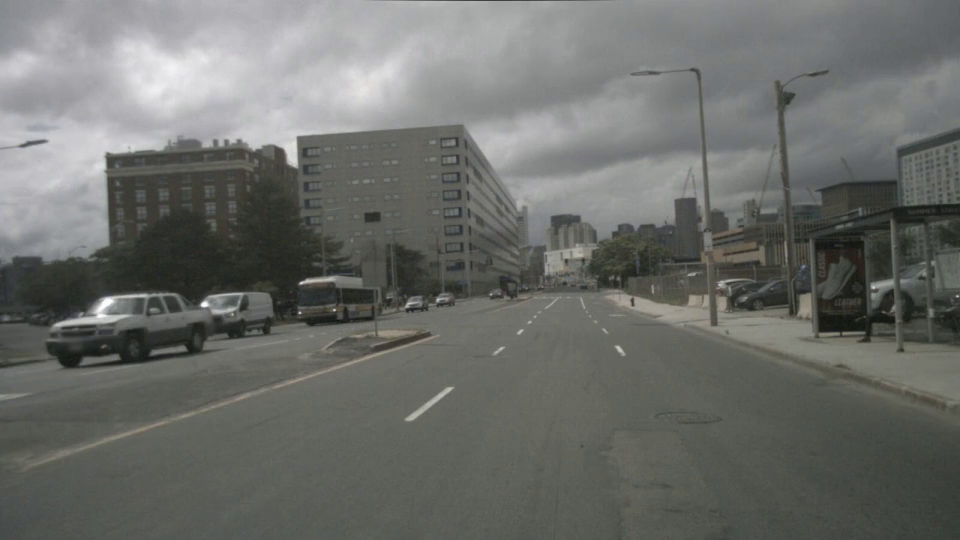}} &
    \raisebox{-0.45\height}{\includegraphics[width=0.212\linewidth]{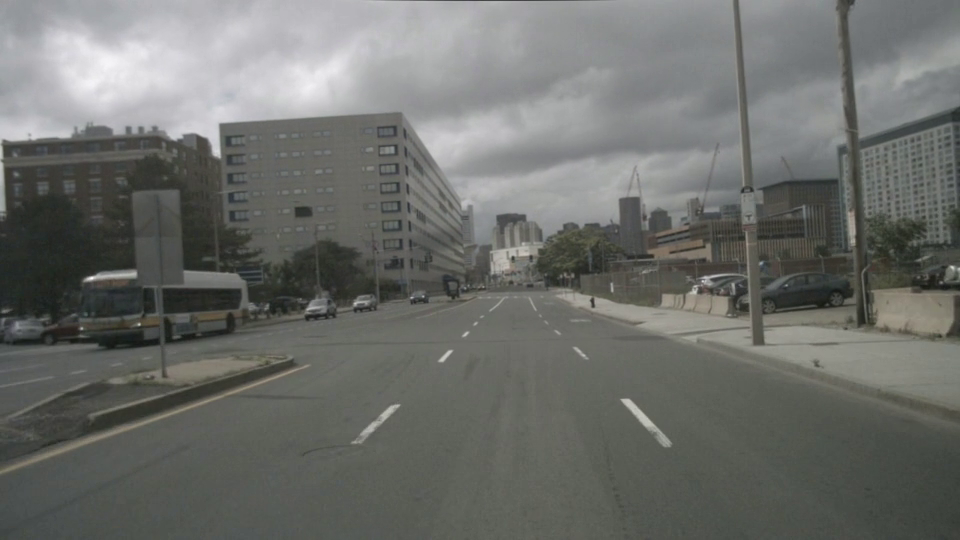}} &
    \raisebox{-0.45\height}{\includegraphics[width=0.212\linewidth]{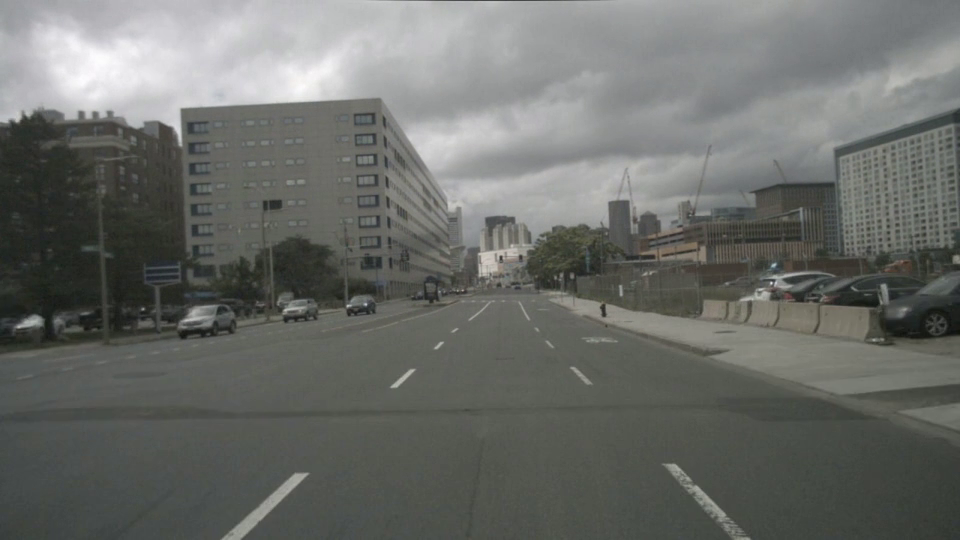}} &
    \raisebox{-0.45\height}{\includegraphics[width=0.212\linewidth]{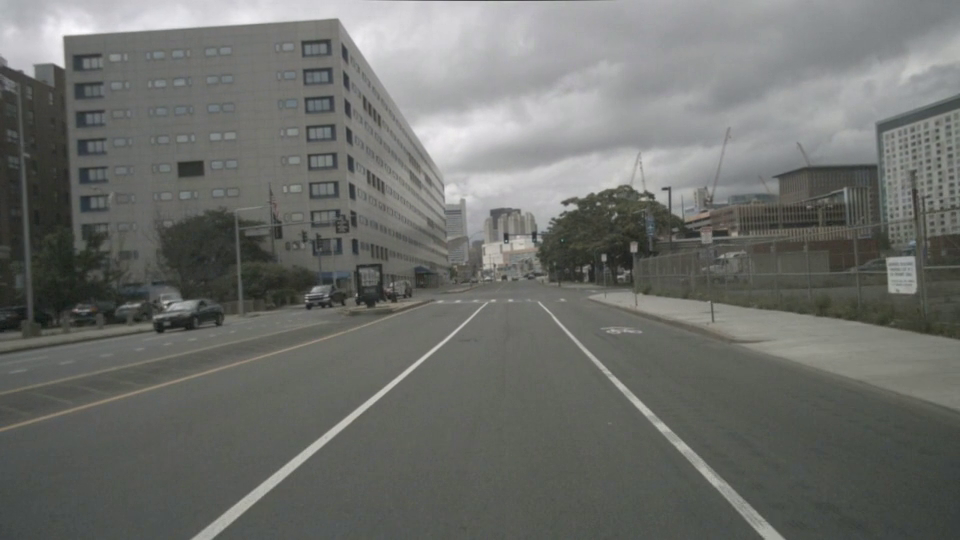}} \\[1pt]
    \makebox[0.134\linewidth]{Blender} &
    \raisebox{-0.45\height}{\includegraphics[width=0.212\linewidth]{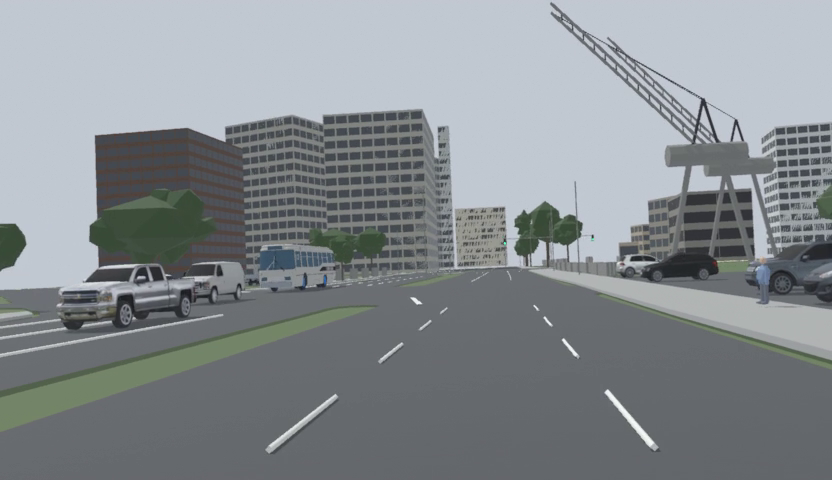}} &
    \raisebox{-0.45\height}{\includegraphics[width=0.212\linewidth]{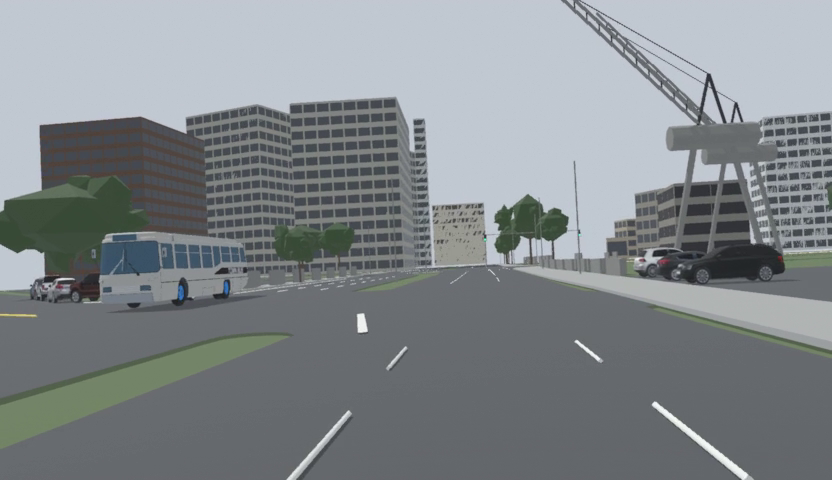}} &
    \raisebox{-0.45\height}{\includegraphics[width=0.212\linewidth]{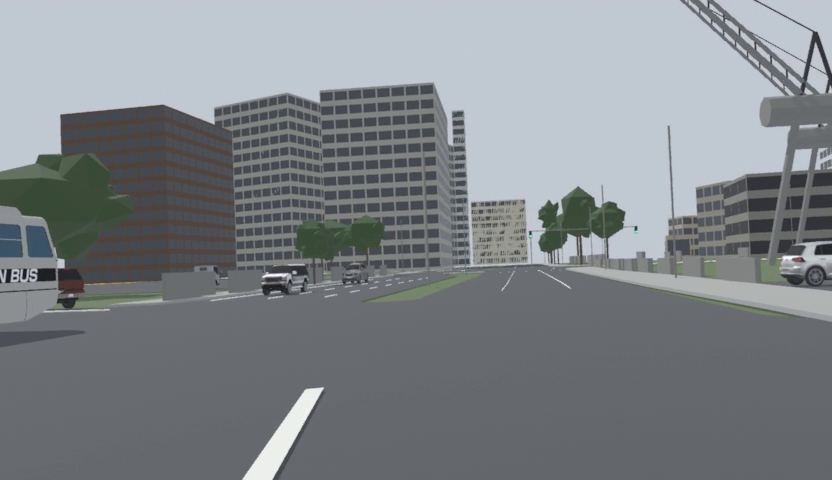}} &
    \raisebox{-0.45\height}{\includegraphics[width=0.212\linewidth]{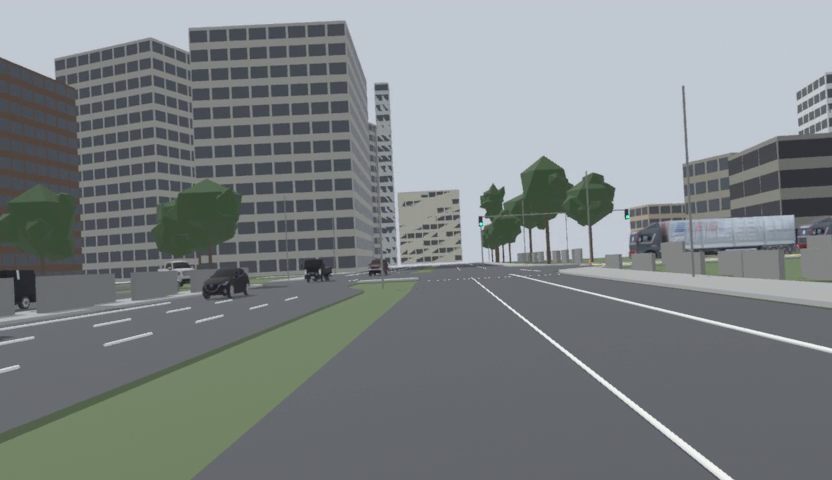}} \\[1pt]
    \makebox[0.134\linewidth]{\textbf{CodeDrive}} &
    \raisebox{-0.45\height}{\includegraphics[width=0.212\linewidth]{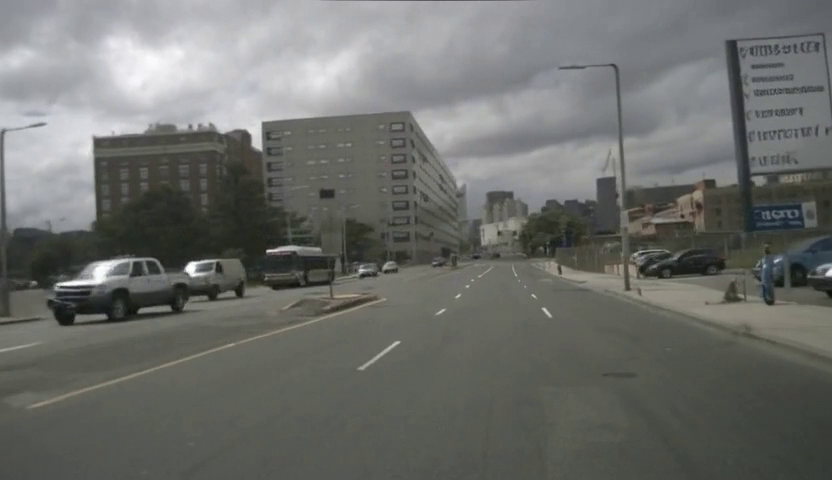}} &
    \raisebox{-0.45\height}{\includegraphics[width=0.212\linewidth]{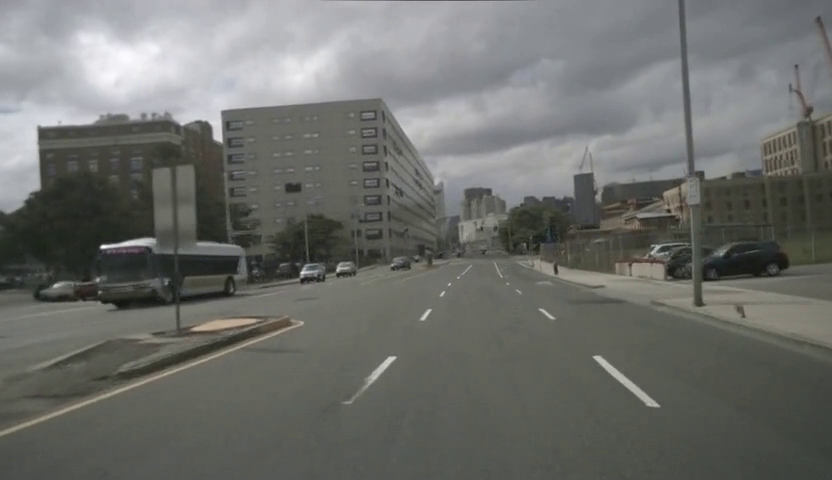}} &
    \raisebox{-0.45\height}{\includegraphics[width=0.212\linewidth]{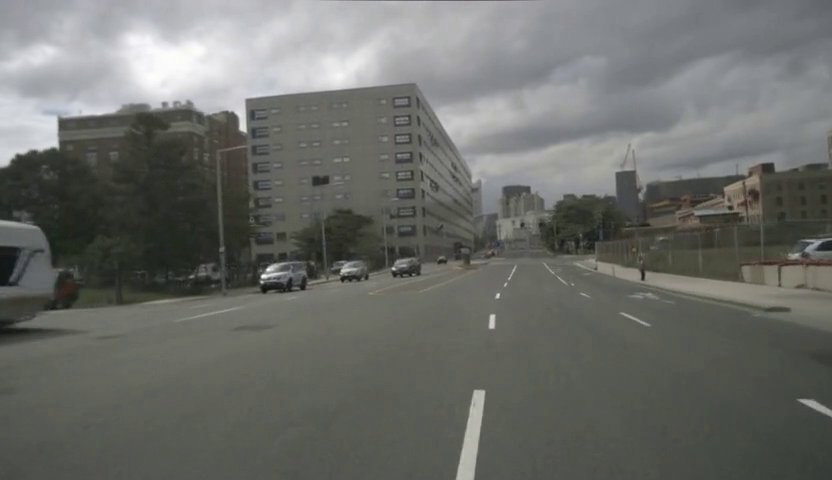}} &
    \raisebox{-0.45\height}{\includegraphics[width=0.212\linewidth]{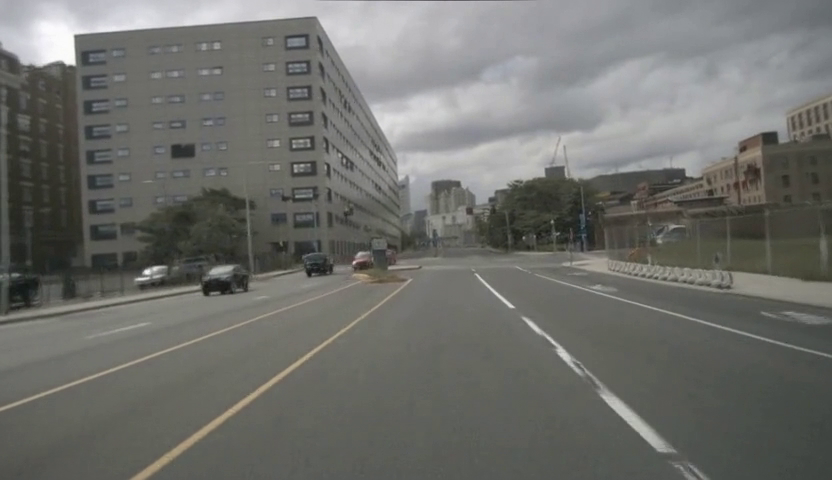}} \\[5pt]
    \multicolumn{5}{c}{\textbf{(b) Added vehicle cuts in from the left}} \\[1pt]
    Time & 1\,s & 2.5\,s & 4\,s & 8\,s \\[2pt]
    \makebox[0.134\linewidth]{Original} &
    \raisebox{-0.45\height}{\includegraphics[width=0.212\linewidth]{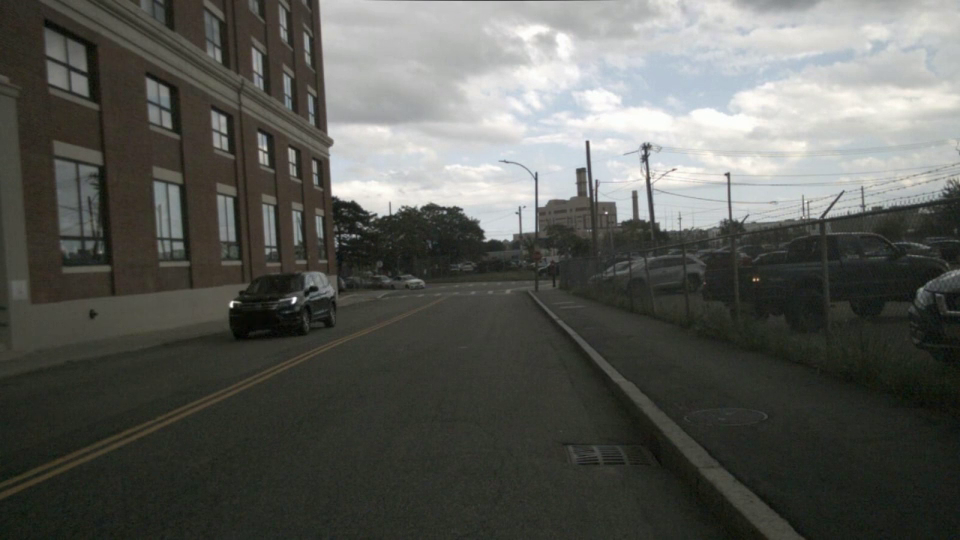}} &
    \raisebox{-0.45\height}{\includegraphics[width=0.212\linewidth]{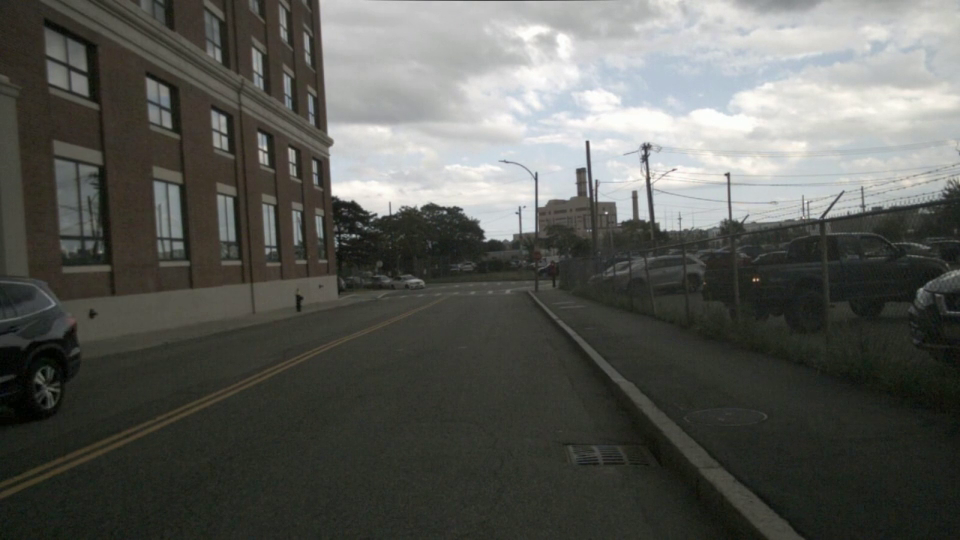}} &
    \raisebox{-0.45\height}{\includegraphics[width=0.212\linewidth]{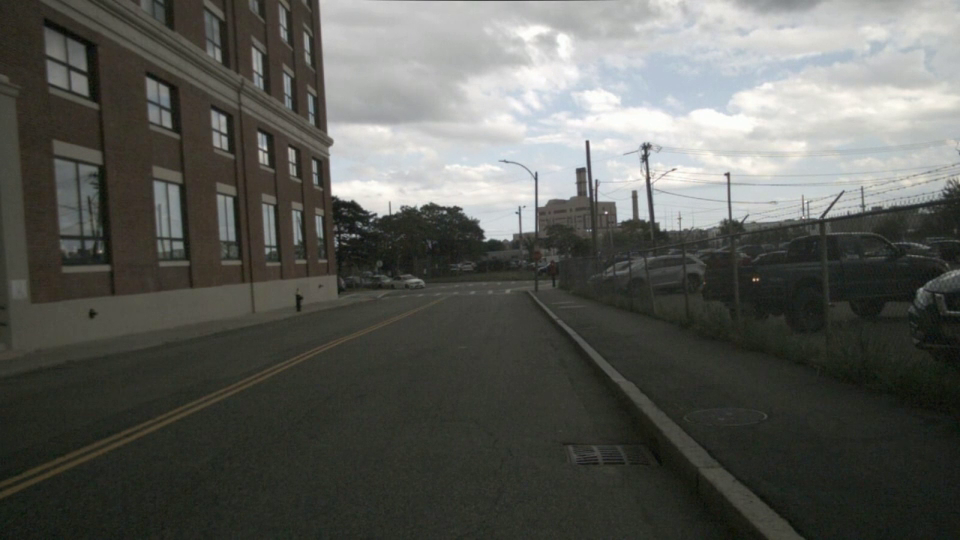}} &
    \raisebox{-0.45\height}{\includegraphics[width=0.212\linewidth]{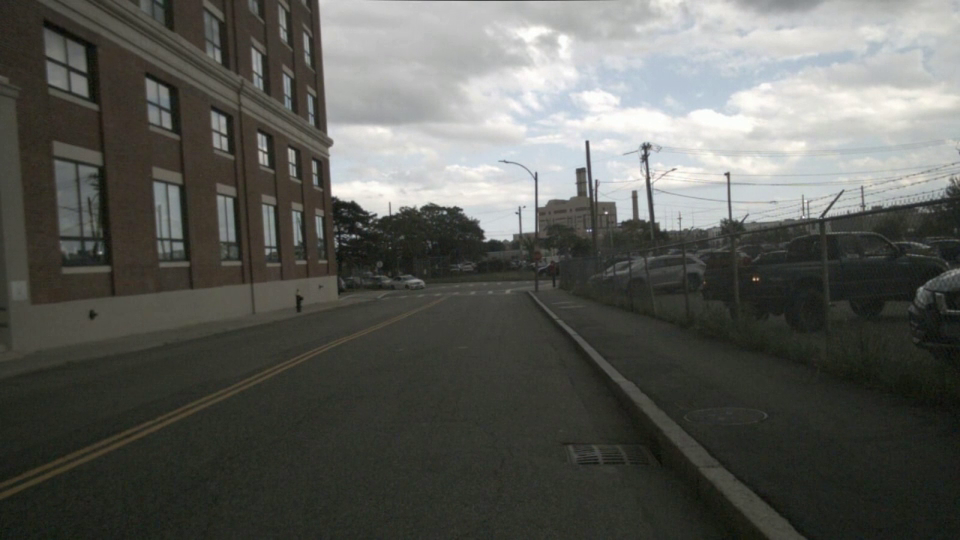}} \\[1pt]
    \makebox[0.134\linewidth]{Blender} &
    \raisebox{-0.45\height}{\includegraphics[width=0.212\linewidth]{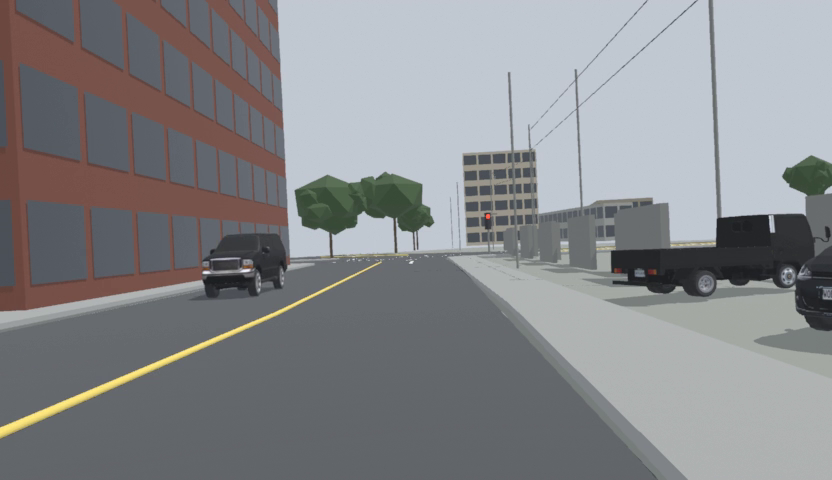}} &
    \raisebox{-0.45\height}{\includegraphics[width=0.212\linewidth]{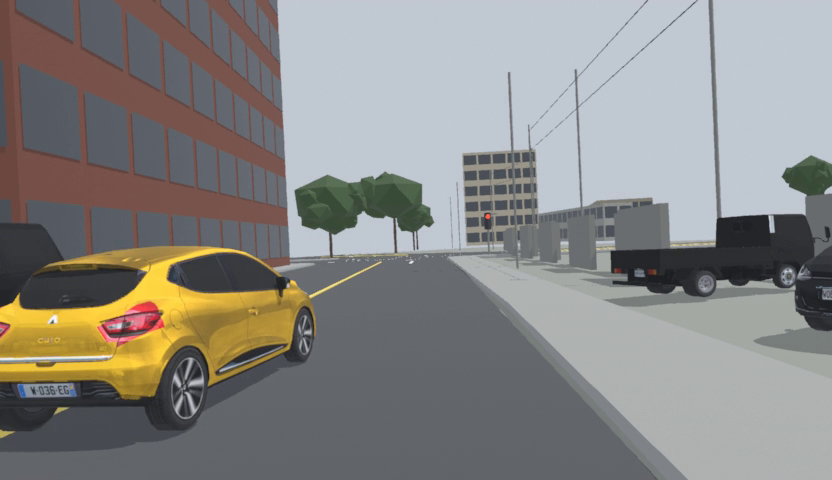}} &
    \raisebox{-0.45\height}{\includegraphics[width=0.212\linewidth]{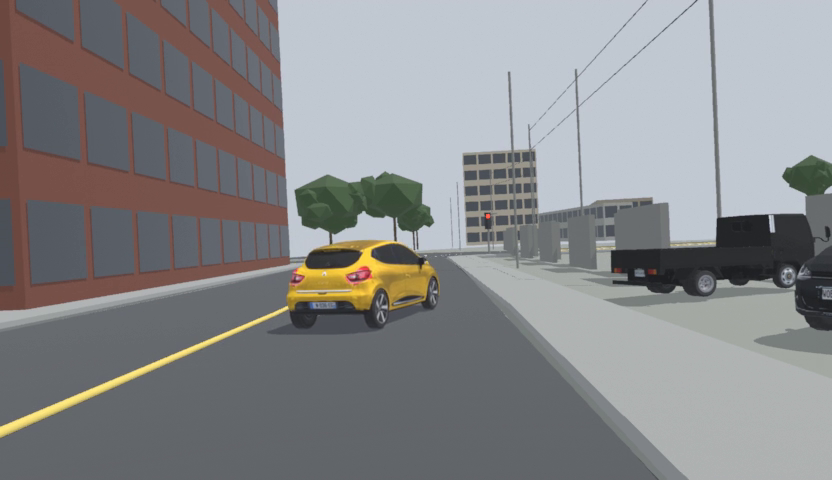}} &
    \raisebox{-0.45\height}{\includegraphics[width=0.212\linewidth]{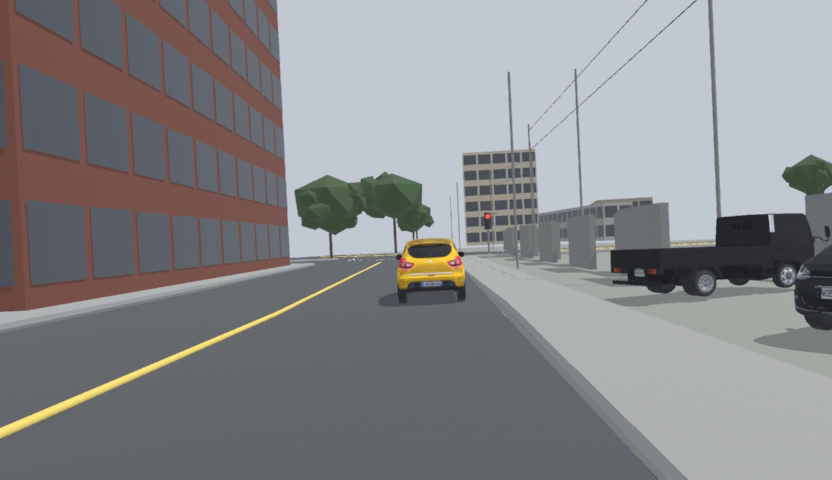}} \\[1pt]
    \makebox[0.134\linewidth]{\textbf{CodeDrive}} &
    \raisebox{-0.45\height}{\includegraphics[width=0.212\linewidth]{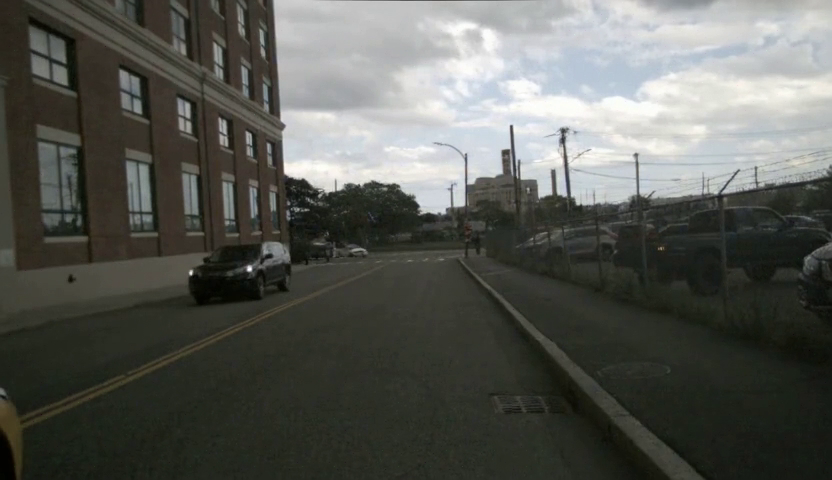}} &
    \raisebox{-0.45\height}{\includegraphics[width=0.212\linewidth]{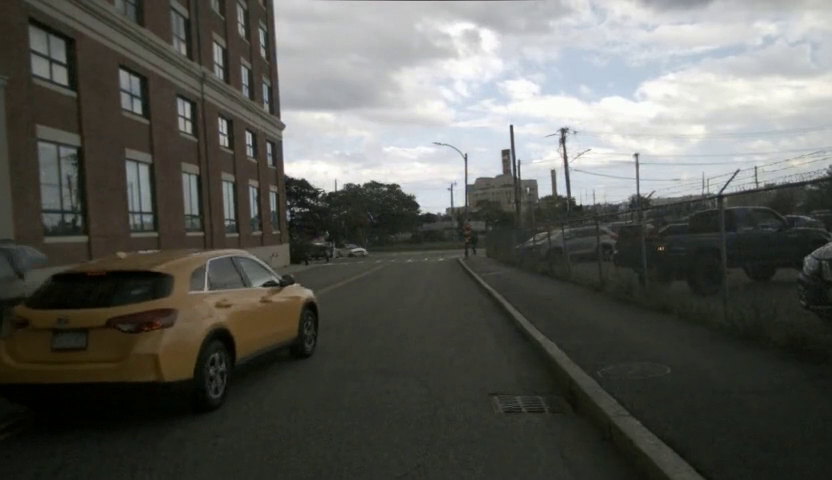}} &
    \raisebox{-0.45\height}{\includegraphics[width=0.212\linewidth]{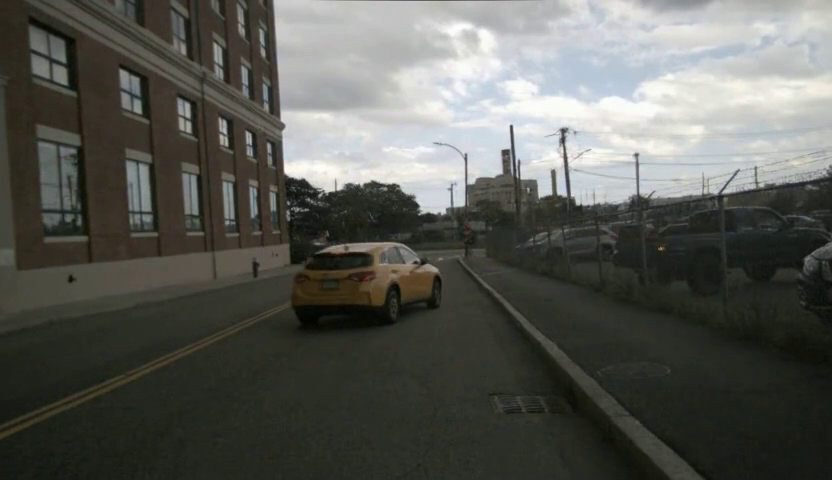}} &
    \raisebox{-0.45\height}{\includegraphics[width=0.212\linewidth]{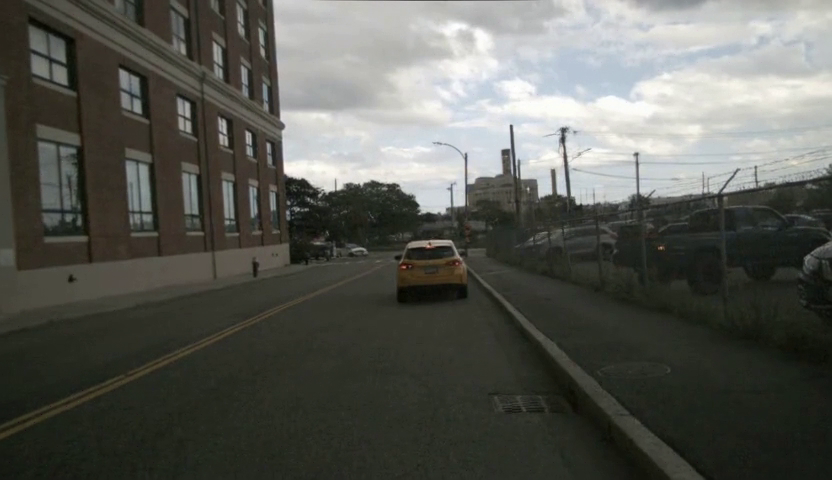}}
    \end{tabular}
    \caption{Trajectory edits in nuScenes. (a) The ego vehicle changes lanes in \texttt{scene\_013}. (b) A yellow car merges ahead of the ego vehicle in \texttt{scene\_085} while the ego trajectory stays fixed. Each column compares the original footage, the edited Blender rendering, and the CodeDrive output at the same elapsed time.}
    \label{fig:counterfactual_ego}
\end{figure}

Figure~\ref{fig:counterfactual_ego} compares the original footage with renderings and generated videos for two trajectory edits. As the ego vehicle changes lanes to the left, the dashed white line initially on the left side of the image gradually moves to the right. In a second scene, we keep the ego trajectory fixed and add a yellow car. In the generated video, the car enters the frame from the left and merges ahead of the ego vehicle, following the edited 3D trajectory.

Overall, CodeDrive achieves the lowest trajectory tracking errors for both large viewpoint changes and ego lane changes, with camera motion in the generated videos following the specified trajectories more closely.

\subsection{Discussion and Limitations}
\label{sec:limitations}

Coverage by 2D boxes captures the positions and extent of buildings and trees in driving views but cannot uniquely determine the 3D layout. For example, a single large building and a row of houses may yield similar unions of projected boxes. Class-level scores also fail to capture the fidelity of facade styles, tree species, or vehicle colors. Missed detections by the reference detector at night or in backlit scenes further affect the scores. The locally flat ground assumption may introduce systematic errors on complex slopes, and collision checks cover only the geometric approximations and annotated trajectories used here.

\section{Conclusion}
\label{sec:conclusion}

CodeDrive decouples the representation of driving scenes as 3D code from pixel rendering. By comparing the coverage of objects within each class across views, the solver can refine layouts without 3D annotations for buildings and trees and actively gather additional observations based on projection residuals. On two datasets, this pipeline achieves higher projection consistency and lower token usage than direct layout editing by the model. Proxy perturbation experiments show that optimizing the layout helps improve spatial consistency in generated videos. Experiments with elevated viewpoints and ego lane changes further show that editing the scene code controls the viewpoint and ego motion in generated videos. Future work will evaluate the temporal consistency of object-level edits and extend the local ground model to complex slopes.

\bibliographystyle{unsrtnat}
\bibliography{references}

\clearpage
\appendix
\section{Supplementary Experiments on 3D Reconstruction}
\label{app:cross_model}

The 48 clips in Table~\ref{tab:cross_model_recon} come from the nuScenes validation set, and some cover the same road segments. All models use 13 frames for planning and then read 12 recorded frames for observations. Active review retains 6 of these frames and introduces 6 new views, yielding 18 observed frames after merging. We perform one discrete update on the initial observations and up to three rounds on the first set of independent observations from real footage, stopping early if the layout remains unchanged for an entire round. After merging the observations, we perform one more discrete update, followed by gap filling and continuous refinement. DeepSeek and Qwen3.5-9B receive independent requests at each stage. Codex reads images interactively, using full-resolution images for the first 8 scenes and thumbnails for the remaining 40, with context shared across scenes. Adjacent scenes 057 and 058 reuse the same static scene plan and observation boxes. We report the original interactive results without incorporating subsequent corrections assisted by full-resolution images.

\subsection{Layout Solver Details and Supplementary Experiments}
\label{app:solver_details}

We evaluate the complete multi-view layout optimization pipeline on two static object classes, buildings and trees. We represent buildings as oriented cuboids and continuously update their ground-plane centers, widths, depths, and heights while keeping orientations fixed. For trees, we update trunk centers, tree heights, and crown radii. The projected bounding volume includes the crown, while the physical footprint covers only the trunk. During discrete optimization, we evaluate the gain from deleting trees visible in multiple frames whose projections lie mostly outside the observed regions. We remove a tree only if deletion substantially improves the score. New buildings inherit facade colors from annotations in real images that match their projections. We place walls and poles according to distance along the trajectory, lateral offset, height, and spacing. In case of a footprint conflict, we either adjust the placement locally or skip the instance.

The two incremental areas in Eq.~\eqref{eq:exact_iou_update} come from unexplained observations and the region outside the existing union, respectively. Holding all other instances fixed, we build two integral images per frame, one for $M_{\mathrm{observed}}^t\setminus M_{\mathrm{projected}}^t$ and one for the region $(M_{\mathrm{observed}}^t\cup M_{\mathrm{projected}}^t)^{\mathsf{c}}$ within the image. For a candidate rectangle clipped to the image, querying the two integral images gives the additional correct and excess coverage in constant time per frame.

In Eq.~\eqref{eq:object_ba_loss}, we use $(\alpha,\beta)=(0.8,1.2)$ for buildings and $(1,1)$ for trees. We decrease the temperature in Eq.~\eqref{eq:soft_box} linearly during optimization so that soft coverage gradually approaches hard rectangular coverage. For parameter $i$, we map a free variable $u_i$ initialized at zero to a normalized change $\Delta_i=\tanh(u_i)$. We update positions additively in the original coordinates and dimensions in log space. Over all $N$ parameters, we compute $\mathcal L_{\mathrm{offset}}=\frac{1}{N}\sum_{i=1}^{N}\Delta_i^2$.

To compare continuous refinement strategies, all settings start from the same layout after gap filling and use identical DeepSeek observations. We jointly optimize instances within each class for 40 steps. The symmetric loss uses unit weights for both classes, while the weighted loss adjusts only the building weights. Changes to building footprints also affect whether tree updates pass the physical checks.

\begin{table}[htbp]
    \centering
    \caption{Solver strategies starting from a fixed layout after gap filling. Both columns report mBoxIoU (\%). The depth and orientation variants both build on the symmetric loss.}
    \label{tab:dmor_ablation}
    \small
    \begin{tabular}{ccc}
    \toprule
    Solver strategy & nuScenes & Waymo \\
    \midrule
    No refinement & 57.246 & 53.959 \\
    One additional round of discrete search & 57.687 & 54.284 \\
    Continuous refinement (symmetric loss) & 57.860 & 54.655 \\
    Continuous refinement (symmetric loss, surface depth) & 57.812 & 54.665 \\
    Continuous refinement (symmetric loss, surface depth, building orientation) & 57.908 & 54.670 \\
    \textbf{Continuous refinement (weighted building loss)} & \textbf{58.084} & \textbf{54.755} \\
    \bottomrule
    \end{tabular}
\end{table}

Table~\ref{tab:dmor_ablation} varies only the solver strategy after gap filling. Compared with no refinement, continuous refinement with a weighted building loss improves mBoxIoU by 0.84 percentage points on nuScenes and 0.80 on Waymo. Table~\ref{tab:dataset_progress} reports cumulative results in execution order, using the weighted building loss for the final step on both datasets.

\begin{table}[htbp]
    \centering
    \caption{Stage-by-stage mBoxIoU (\%) for DeepSeek on 48 clips from each dataset.}
    \label{tab:dataset_progress}
    \small
    \begin{tabular}{cccccc}
    \toprule
    Dataset & Initial fit & Discrete search & Active review & Gap filling & Refinement \\
    \midrule
    nuScenes & 45.99 & 53.41 & 54.89 & 57.25 & \textbf{58.08} \\
    Waymo & 42.87 & 51.18 & 52.74 & 53.96 & \textbf{54.76} \\
    \bottomrule
    \end{tabular}
\end{table}

Of the 768 evaluation frames on nuScenes, 606 remain after excluding every frame read by any model during planning, independent observation, or active review. On these frames, the full method improves mBoxIoU over the initial fit by 13.06, 12.03, and 11.89 percentage points for Qwen3.5-9B, DeepSeek, and Codex, respectively. These frames come from the same clips as the input views, so the results measure only within-clip generalization across views.

\subsection{Controlled Comparison with Direct 3D Layout Editing}
\label{app:direct_edit}

Both methods share the same initial plan and fitted layout. For direct editing, DeepSeek receives real images, camera parameters, road boundaries, a simplified 3D layout, and the projected boxes of each instance in up to four views. It returns instructions to delete, add, or update instances. The executor checks parameter ranges, road encroachment, and collisions with road users and existing objects. It rejects invalid operations without searching for alternative placements. The second round uses the same recorded frames selected by our method during active review and recomputes projections from the first round of direct editing. Evaluation boxes are used only for scoring afterward. This design holds observed viewpoints fixed and cannot isolate the contribution of active frame selection.

Both pipelines use one planning request and two rounds of follow-up requests. In direct editing, 7 requests on nuScenes and 5 on Waymo reached the output limit. All completed after retries. Even counting only successful requests, our full method reduces mean total token usage by 40.62\% and 43.12\%, respectively, compared with two rounds of direct editing. Token counts measure only model input and output volume and exclude local geometric computation.

Within each dataset, we resample clips with replacement 10,000 times, sharing the sampled clip indices across both methods and both classes in each replicate. We compute the difference in mean mBoxIoU between the full method and two rounds of direct editing, subtracting the latter from the former. The 2.5th and 97.5th percentiles define the 95\% confidence interval. The gain is 7.43 percentage points on nuScenes (95\% interval $[5.80,9.10]$) and 8.54 on Waymo ($[6.98,10.03]$). On each dataset, the full method achieves higher mBoxIoU on 44 of 48 clips. Some clips cover the same road segments, so the intervals reflect variability at the clip level.

\section{World Renderer Implementation and Pretrained Weights}
\label{app:renderer}

We implement the generative world renderer of CodeDrive using SolarRenderer~\citep{fang2026solarrenderer}. We retain its MiniMax-H3 video generation backbone and initialize the low-rank adapters with the publicly released control LoRA weights. We pair proxy videos obtained by executing the scene code with their corresponding real videos and fine-tune the adapters according to Eq.~\eqref{eq:video_flow}. In the main text, CodeDrive denotes the complete framework for scene code reconstruction, editing, and video generation.

\section{Scale Calibration and Error Computation for Counterfactual Viewpoints}
\label{app:camera_scale}

Full-trajectory alignment can absorb some scale and orientation errors. To measure the magnitude of the edits directly, we sample every fourth frame starting at frame 0, include the final frame, and use only the first frame to establish the coordinate system. We compute pitch error at the remaining 31 sample times. To recover the scale of the monocular trajectory, we use the ratio of the known horizontal ego displacement to the estimated horizontal camera displacement between frames 60 and 123. We then subtract the original camera position at frame 60 from the estimated position at that frame and project the difference onto the vertical axis and the original camera's horizontal backward direction. We measure absolute errors relative to the targets of 5\,m and 14\,m, respectively. This estimate uses only scenes with at least 5\,m of horizontal displacement during the constant-offset tracking segment and an optical axis that deviates by at most $5^\circ$ from its direction at frame 60. We average all metrics with equal weight per scene.

\end{document}